\documentclass[sigconf,9pt,nonacm]{acmart}
\usepackage{xcolor}
\usepackage{booktabs}
\usepackage{float}
\usepackage{amsmath}
\usepackage{tikz}
\usetikzlibrary{arrows.meta,positioning}
\usepackage{tabularx}
\usepackage{array}
\usepackage{enumitem}
\usepackage{subcaption}
\usepackage[normalem]{ulem}

\newcommand{\sysname}{FoliaRT}
\newcommand{\papertitle}{Physics-Guided Neural Surrogates for Tree-Canopy Electromagnetic Responses in Sub-6 GHz Wireless Ray Tracing}%

\newcommand{\widerow}[1]{\makebox[\textwidth][c]{\begin{minipage}{1.10\textwidth}#1\end{minipage}}}

\usepackage{acro}

\DeclareAcronym{go}{
    short = GO,
    long = geometric optics
}
\DeclareAcronym{lad}{
    short = LAD,
    long = leaf area density
}
\DeclareAcronym{tls}{
    short = TLS,
    long = terrestrial laser scanning
}
\DeclareAcronym{lidar}{
    short = LiDAR,
    long = light detection and ranging
}
\DeclareAcronym{mmwave}{
    short = mmWave,
    long = millimeter-wave
}
\DeclareAcronym{deeponet}{
    short = DeepONet,
    long = Deep Operator Network
}
\DeclareAcronym{dda}{
    short = DDA,
    long = discrete dipole approximation
}
\DeclareAcronym{fem}{
    short = FEM,
    long = finite-element method
}
\DeclareAcronym{rf}{
    short = RF,
    long = radio frequency
}
\DeclareAcronym{fr1}{
    short = FR1,
    long = Frequency Range 1
}

\newcommand{\canopystate}{canopy state}
\newcommand{\canopystates}{canopy states}

\newcommand{\canopyresponse}{canopy response}

\newcommand{\canopyportal}{canopy portal}

\newcommand{\learnedportal}{learned canopy portal}

\newcommand{\physicsmodelshort}{physics model}

\DeclareAcronym{po}{short=PO,long=physical optics}

\newcommand{\realization}{realization}
\newcommand{\realizations}{realizations}

\newcommand{\sionnart}{SionnaRT}
\newcommand{\noveg}{no vegetation}

\newif\ifdraftnotes
\draftnotesfalse   %
\definecolor{ctoutline}{RGB}{14,105,101}
\definecolor{ctreview}{RGB}{166,92,25}
\definecolor{ctblue}{RGB}{27,81,156}

\newif\ifincludeoutline
\includeoutlinetrue

\definecolor{ctprov}{RGB}{204,102,0}

\begin{document}
\title{\papertitle}
\author{%
Saif Ur Rahman,
Rafid Umayer Murshed,
Elahé Soltanaghai
}

\affiliation{%
    \institution{University of Illinois Urbana-Champaign}
    \country{}
}

\email{{saifu2,rum3,elahe}@illinois.edu}

\renewcommand{\shortauthors}{Ur Rahman et al.}

\begin{abstract}
Accurately modeling radio propagation through vegetation is essential for wireless coverage prediction and network planning. However, conventional ray tracers often rely on simplified foliage representations that primarily account for attenuation, overlooking the directional scattering caused by electromagnetic interactions within tree canopies. Detailed electromagnetic simulations can capture these interactions but are computationally prohibitive for large-scale wireless scenes. We present \sysname{}, a reusable neural canopy representation that enables efficient, physics-informed vegetation modeling in site-specific ray tracing. \sysname{} first develops a tractable multiple-scattering model to generate electromagnetic responses across diverse canopy structures and incident wave conditions. Using these responses, we train a morphology-conditioned neural model, the \learnedportal{}, that predicts transmission, absorption, and directional scattering without requiring detailed foliage reconstruction. Unlike scene-specific neural wireless models, \sysname{} can be integrated into different 3D environments through conventional ray-tracing frameworks such as \sionnart{}. We evaluate \sysname{} against full-wave electromagnetic simulations, held-out \canopystates{}, and real-world wireless measurements. \sysname{} computes a canopy response in a few milliseconds, up to 35{,}000$\times$ faster than our electromagnetic scattering model. In an end-to-end evaluation using real-world AERPAW UAV measurements, \sysname{} reduces median received-power prediction error by 53\,\%, from 4.2\,dB with conventional ITU-R vegetation modeling to 2.0\,dB.

\end{abstract}

\maketitle
\section{Introduction}
\label{sec:01}

\begin{figure}[t]
  \centering
  \includegraphics[width=\columnwidth]{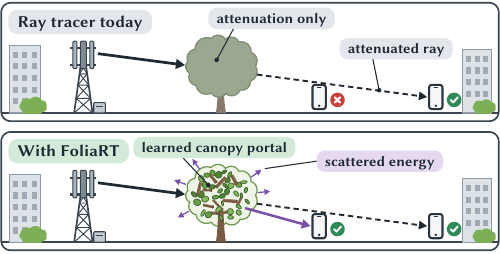}
  \caption{\relax\textbf{\sysname{} models how tree canopies scatter radio power, not only how they attenuate it.}}
  \label{fig:canopytwin-teaser}
  \Description{Two panels: a conventional ray tracer only attenuates a ray passing through a tree, while FoliaRT's learned canopy portal also scatters energy toward receivers outside the direct path.}
  \vspace{-2em}
\end{figure}

Outdoor wireless signals frequently propagate through or around trees and other vegetation, from urban streets and agricultural fields to wildland-urban interfaces~\cite{torrico2019vegetation,vougioukas2013orchard}. Accurately representing these interactions is important for wireless coverage prediction and network planning, where site-specific ray tracing is widely used to simulate radio propagation in three-dimensional environments~\cite{seidel1994site,fuschini2015raytracing}. Modern ray tracers, such as \sionnart{}~\cite{hoydis2023sionnart} and Wireless InSite~\cite{remcomWirelessInsite}, model different wireless interactions with objects in the environment~\cite{hoydis2023sionnart,sionna2025technical,remcomWirelessInsite}. However, tree canopies present a distinct electromagnetic challenge. At sub-6-GHz frequencies used by 5G cellular networks and common Wi-Fi systems, many leaves and fine woody elements have dimensions comparable to the radio wavelength. As radio waves propagate through the canopy, successive interactions with these elements give rise to multiple scattering, redistributing energy across different directions~\cite{savage2003vegetation,dejong2004tree}. Consequently, tree canopies affect not only received signal strength but also the directions from which signals arrive, making their accurate representation essential for wireless propagation prediction.

The electromagnetic behavior of vegetation has been extensively studied through analytical and statistical scattering models, as well as numerical electromagnetic simulations~\cite{ulaby1990mimics,dejong2004tree,kurum2019scobiveg}. Among these approaches, full-wave solvers can resolve electromagnetic interactions among individual foliage elements, but their computational and memory requirements make them impractical for modeling entire canopies within large wireless scenes~\cite{ansysHFSS,yurkin2011adda}. Consequently, conventional ray tracers often represent vegetation through simplified attenuation models~\cite{ituP833,weissberger1982trees}, which overlook directional scattering and can introduce coverage prediction errors, particularly under seasonal foliage changes~\cite{kozma2024seasonal,dash2026experimental}. Other approaches explicitly represent foliage geometry using surface-based ray tracing, with promising results particularly at \ac{mmwave} frequencies~\cite{lai2023digitalfoliage,blumenstein2025awpl,blumenstein2025fnwf}. However, surface-based approximations do not necessarily capture scattering by wavelength-scale and subwavelength foliage elements at sub-6-GHz frequencies~\cite{ewe2000dense,koh2005thindisks}. This raises a fundamental question: \emph{How can we efficiently represent directional canopy scattering in conventional ray tracers without costly electromagnetic simulations?}

To address this question, we present \sysname{}, a neural canopy representation designed to bridge the gap between electromagnetic fidelity and efficient wireless ray tracing. Our key insight is to model each tree canopy as a reusable \emph{\canopyportal{}} that predicts its aggregate electromagnetic response to an incoming radio wave (Fig.~\ref{fig:canopytwin-teaser}). Instead of explicitly tracing volume scattering interactions with individual leaves and branches, \sysname{} represents a canopy through a compact \emph{\canopystate{}}, including crown dimensions, foliage density, and leaf orientation statistics. Given this state and the incident wave's frequency, direction, and polarization, the \learnedportal{} predicts how incident power is divided among transmission, absorption, and scattering, together with the angular distribution of scattered power. The learned canopy portal can then be integrated into accelerated ray-tracing frameworks, such as \sionnart{}, which continue to model propagation and interactions with buildings, terrain, and other scene geometry. This modular approach combines physics-informed neural modeling of vegetation with the flexibility of modern differentiable ray-tracing frameworks. Importantly, unlike end-to-end neural wireless field models~\cite{zhao2023nerf2,lu2024newrf,rahman2026winerf} trained for a specific environment, \sysname{} learns a reusable mapping from \canopystates{} and incident wave conditions to electromagnetic responses. Once trained across diverse canopy structures, the same portal can be applied to trees in different environments without retraining for each scene. However, realizing this approach introduces several technical challenges: 

\textbf{First, obtaining accurate electromagnetic training data for vegetation is computationally expensive.} At sub-6-GHz frequencies, leaves and fine woody elements can be comparable to the wavelength, limiting the applicability of both small-particle~\cite{bohren1998absorption,levine1985thindisks} and high-frequency surface approximations~\cite{willis1988physicaloptics,fuschini2015raytracing}. Although full-wave solvers provide a reference for electromagnetic accuracy, their computational requirements make it impractical to generate sufficiently diverse training data for realistic canopies. To address this challenge, we develop a tractable physics-based multiple-scattering model that accounts for electromagnetic interactions within synthetic canopies. We validate its accuracy against independent full-wave simulations and use it to generate diverse canopy responses at substantially lower computational cost. However, even this reduced model remains too expensive for repeated evaluation within large-scale ray tracing. Instead, we use it exclusively offline to generate training data, allowing the learned canopy portal to replace costly electromagnetic computations during ray-tracing inference.

\textbf{Second, learning the canopy response from compact morphology descriptors is challenging because the exact internal structure of a tree is generally unknown.} Measurements such as \ac{lidar} and \ac{tls} can estimate crown dimensions, \ac{lad}, and branching structure, but cannot reliably recover the properties of individual foliage elements~\cite{raumonen2013qsm,beland2021lad,hosoi2015leafangle,ulaby1987dielectricII}. Consequently, multiple microscopic \realizations{} can share the same \canopystate{} while producing different scattering patterns. Our key insight is to capture this variability through an ensemble-averaged angular scattering distribution over plausible canopy realizations. We generate multiple \realizations{} for each \canopystate{} and compute their electromagnetic responses using our physics-based model. We then train the \learnedportal{}, neural networks that take physics-guided features of the \canopystate{} and the incident wave and predict the power split and a directional scattering pattern.  Together with the predicted transmission and absorption fractions, this provides a compact, reusable representation of the canopy's electromagnetic response.

\textbf{Finally, integrating the learned canopy response into conventional ray tracing requires reconciling two different propagation representations.} The portal characterizes the aggregate response of a canopy to an incident wave, whereas a ray tracer propagates discrete rays and evaluates their interactions with scene geometry. Directly treating a canopy-scale response as a conventional surface interaction may not preserve its physical meaning, particularly when rays intersect different portions of the crown. We investigate how the \learnedportal{} can be incorporated into \sionnart{} to represent canopy transmission and directional scattering while retaining conventional ray-tracing interactions with surrounding objects, including tree trunks and other scene geometry. This integration allows vegetation responses to be queried efficiently within larger wireless scenes without explicitly reconstructing or tracing individual foliage elements.

We evaluate \sysname{} at three levels. First, against independent full-wave electromagnetic simulations, our physics-based multiple-scattering model achieves median errors of 0.34, 0.30, and 0.53\,dB in transmitted, absorbed, and scattered power, respectively, and a median 4.2\,\% total-variation difference in directional scattering (Sec.~\ref{sec:07_r1}). Second, on held-out canopy states, species, crown sizes, and frequencies, the \learnedportal{} achieves 5.4--6.1\,\% median directional-pattern error relative to the physics model, while predicting canopy responses approximately $35{,}000\times$ faster than that model (Secs.~\ref{sec:07_r3} and~\ref{sec:07_r4}). Finally, we evaluate end-to-end received-power prediction against public AERPAW UAV measurements at 3.32\,GHz. \sysname{} achieves 2.0\,dB median absolute error, compared with 4.2\,dB for the strongest vegetation-model baseline, ITU RET, a 53\,\% reduction (Sec.~\ref{sec:07_headline}).

This paper makes four main contributions:

\begin{itemize}[noitemsep, topsep=0pt, leftmargin=*]
    \item We introduce \sysname{}, whose \learnedportal{}, a morphology-conditioned neural model, efficiently predicts canopy scattering responses across diverse canopy structures and RF conditions.

    \item We develop a computationally tractable multiple-scattering model that captures transmission, absorption, and directional scattering within tree canopies.

    \item We integrate \sysname{} into \sionnart{} to enable efficient, vegetation-aware propagation simulation across different 3D environments.

    \item  We extensively evaluate \sysname{} using full-wave electromagnetic simulations, held-out \canopystates{}, and real-world wireless measurements, demonstrating its accuracy, generalization, and computational efficiency.
\end{itemize}

\section{Background and Related Work}
\label{sec:02}
Existing approaches to modeling vegetation range from empirical foliage-loss models to detailed electromagnetic scattering simulations. Empirical models are inexpensive, but represent the effect of vegetation primarily as additional path loss, without distinguishing absorption from scattering. More detailed electromagnetic models can capture these interactions, including successive scattering among canopy elements, but repeatedly evaluating them across different trees and incident waves is computationally expensive.

Table~\ref{tab:vegetation-approaches} compares how representative models describe vegetation, what propagation quantities they predict, and whether they resolve scattering direction or demonstrate differentiable ray-tracing integration. Directional scattering matters when redirected energy reaches receivers outside the original ray path; differentiable integration enables sensitivity analysis with respect to continuous canopy properties.

\begin{table*}[t]
\centering
\caption{Comparison of representative vegetation propagation models. A check indicates a capability demonstrated in the cited work; a cross indicates it was not demonstrated.}
\label{tab:vegetation-approaches}
\fontsize{8.1}{9.5}\selectfont
\setlength{\tabcolsep}{4pt}
\renewcommand{\arraystretch}{1.15}
\begin{tabularx}{\textwidth}{@{}>{\raggedright\arraybackslash}p{0.20\textwidth}>{\raggedright\arraybackslash}p{0.24\textwidth}>{\raggedright\arraybackslash}Xcc@{}}
\toprule
\textbf{Method} &
\textbf{Vegetation representation} &
\textbf{Propagation output} &
\shortstack{\textbf{3D directional}\\\textbf{scattering}} &
\shortstack{\textbf{Differentiable}\\\textbf{RT integration}}\\
\midrule
Weissberger~\cite{weissberger1982trees} &
Foliage path depth &
Excess path loss &
$\times$ & $\times$\\
ITU-R P.833 (empirical)~\cite{ituP833} &
Vegetation depth, fitted coefficients &
Excess path loss &
$\times$ & $\times$\\
ITU-R P.833 (RET)~\cite{ituP833,alnuaimi1998ret} &
Statistical foliage properties &
Attenuation and scattered power &
$\checkmark$ & $\times$\\
de Jong and Herben~\cite{dejong2004tree} &
Statistical leaves and branches &
Directional scattered fields, path loss &
$\checkmark$ & $\times$\\
Lai et al.~\cite{lai2023digitalfoliage} &
Explicit 3D tree geometry &
Directional channel characteristics &
$\checkmark$ & $\times$\\
\textbf{\sysname{} (ours)} &
\textbf{Compact canopy descriptors} &
\textbf{Transmission, absorption, 3D scattering, RSS} &
$\checkmark$ & $\checkmark$\\
\bottomrule
\end{tabularx}
\end{table*}

\subsection{Vegetation in site-specific ray tracing}

Site-specific ray tracing follows radio paths through a three-dimensional
scene, with reflection, transmission, diffraction, and diffuse-scattering
models for interactions with its objects~\cite{seidel1994site,fuschini2015raytracing,hoydis2023sionnart,sionna2025technical}.
These methods have proved useful for buildings and other large
structures. A tree crown is different: leaves and fine woody elements
span subwavelength and wavelength-scale dimensions in cellular and
Wi-Fi bands. Their scattering cannot always be represented by the
surface-interaction laws used for electrically large objects
~\cite{ewe2000dense,koh2005thindisks}. Explicitly adding more leaf
geometry to a ray tracer therefore does not, by itself, resolve the
choice of electromagnetic interaction model.

A common alternative is to add excess attenuation to paths crossing
vegetation. Weissberger's model and empirical formulas in ITU-R P.833
are examples, and measurements have established the sensitivity of
foliage loss to vegetation and link conditions
~\cite{weissberger1982trees,ituP833,savage2003vegetation,vougioukas2013orchard}.
ITU-R P.833 also covers radiative-energy-transfer formulations;
the entire recommendation should not be reduced to a scalar loss
model~\cite{ituP833,alnuaimi1998ret,leonor2018dret}.
Nevertheless, a loss-only correction does not tell the ray tracer
how much power the crown absorbs, how much it redirects, or where
the redirected power travels. That missing information matters
when a receiver obtains energy scattered outside the original path.

A more detailed approach is to construct digital trees or stochastic
foliage and calibrate their interactions using measured channels.
High-frequency studies report encouraging agreement for path loss,
angular structure, and delay-domain quantities, including at 28,
60, and 80 GHz
~\cite{bas2018foliage,lai2023digitalfoliage,zhang2022hybrid,blumenstein2025awpl,blumenstein2025fnwf}.
These methods establish the value of foliage geometry and careful
calibration. Their assumptions are less directly transferable to
lower-frequency leaves and twigs whose sizes are not uniformly
large relative to the wavelength. Moreover, terrestrial laser
scanning can estimate crown structure and leaf area density but
does not reliably reveal every occluded leaf and fine branch
~\cite{raumonen2013qsm,beland2021lad}.
Vegetation dielectric properties introduce additional variation
~\cite{ulaby1987dielectricII}. These practical limits motivate
a response based on measurable canopy statistics rather than a
fully reconstructed microscopic tree.

\subsection{Electromagnetic models of canopy scattering}

Statistical electromagnetic models treat vegetation as an ensemble
of leaves and woody elements with specified sizes, orientations,
and dielectric properties. Models such as MIMICS and layered-canopy
scattering formulations predict aspects of scattering and
transmission without requiring the exact position of each element
~\cite{ulaby1990mimics,karam1992layered,wang2007foliage}.
Bistatic vegetation models further establish the importance of
scattering direction and polarization~\cite{kurum2019scobiveg}.
This body of work provides a physical basis for describing a
crown through statistics, rather than regarding vegetation only
as additional loss.

Other work brings tree-scattered power into link-level propagation.
De Jong and Herben model the scattering contribution of trees in
urban microcells, while Chee and colleagues study tree scattering
in rural residential settings at 3.5 GHz
~\cite{dejong2004tree,chee2014tree}.
Comparisons with measurements in vegetated neighborhoods confirm
that accounting for vegetation interactions is useful for
site-specific predictions~\cite{torrico2019vegetation}.
These models address particular propagation geometries; they do
not directly expose the reusable, three-dimensional crown response
needed to vary morphology, incidence, and polarization independently
of the surrounding scene.

At higher physical detail, Foldy--Lax multiple-scattering theory
couples the fields exchanged among scatterers
~\cite{foldy1945multiple,lax1951multiple}.
Hybrid numerical methods combine such interactions with more
detailed electromagnetic object models and have extended vegetation
simulation to complex stands and forests
~\cite{huang2018tmat,gu2021hybrid,gu2022forest,jeong2023fastmultiple,jeong2025fhmstm}.
Full-wave methods, including the discrete-dipole approximation,
provide an independent accuracy reference
~\cite{yurkin2011adda}.
The difficulty is not that detailed simulation is impossible, but
that repeatedly solving many different crown \realizations{} and
incident-wave conditions is expensive within a scene-scale
ray-tracing workflow. This suggests calculating physically grounded
responses offline and reusing their predictions during ray tracing,
while checking the accuracy of the approximate physics separately
against full-wave results.

\begin{figure*}[t]
  \centering
  \includegraphics[width=\textwidth]{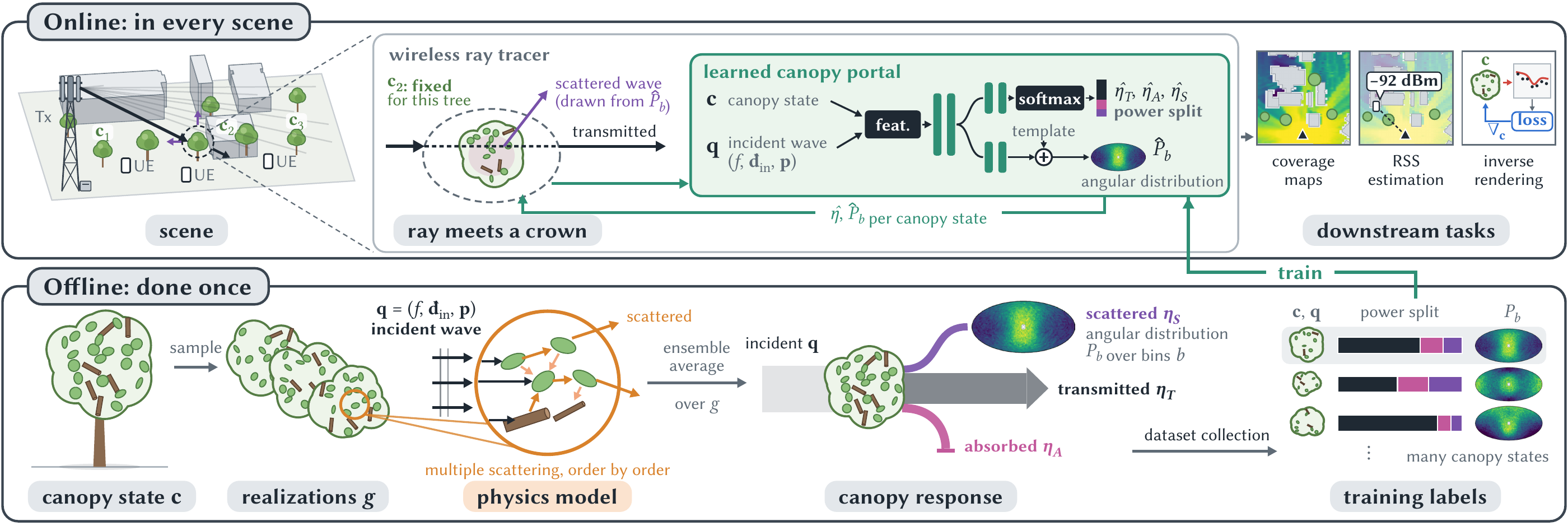}
  \caption{\relax\textbf{Overview of the offline canopy-response modeling and online ray-tracing workflow.}}
  \label{fig:canopytwin-system}
  
  \Description{Offline, realizations of a canopy state are solved by the \physicsmodelshort{} and averaged to train the \learnedportal{}; online, a ray that meets a crown queries the portal and splits its power into transmitted, absorbed, and scattered parts.}
\end{figure*}

\subsection{Learned representations for wireless propagation}

Learning-based RF methods have reduced the need to solve or measure
every scene configuration explicitly. Neural radio fields such as
NeRF2, NeWRF, RFCanvas, and WiNeRF learn site-dependent propagation
representations from measurements or scene supervision
~\cite{zhao2023nerf2,lu2024newrf,chen2024rfcanvas,rahman2026winerf}.
Other work uses propagation-aware learning to predict wireless
fields or constructs learned geometric simulation models
~\cite{murshed2026puhno,hehn2025wigatr}.
These contributions address difficult scene-level reconstruction
and prediction problems, but their usual output is a radio field
or channel associated with a scene, rather than a transferable
scattering response for one class of objects.

Closer to this goal, learned object representations, material
models, and differentiable RF rendering make individual
interactions usable within or alongside physical simulators
~\cite{chen2025rfscape,an2025radiotwin,chen2026rfdt}.
They demonstrate why object-level learning is useful: a simulator
can reuse an interaction model instead of relearning the entire
scene. Vegetation raises a distinct question because the exact
positions and orientations of thousands of microscopic scatterers
are generally unknown. A useful crown model must therefore predict
an aggregate response conditioned on canopy morphology, not simply
fit the response of a fixed reconstructed object.

Our approach combines these lines of work at a different level.
Rather than learning a complete site-specific channel, \sysname{}
learns a mapping from compact \canopystates{} and the incident
wave to the \emph{realization-averaged power response} of a crown:
forward transmission, absorption, and the angular distribution of
off-axis scattering. This is related in spirit to learning a family
of input--output mappings~\cite{lu2021deeponet}, but its contribution
is the reusable vegetation interaction and its coupling to ray
tracing, not a claim that the network architecture alone is new.
The response is trained using an approximate coupled-scattering
model and does not predict phase-resolved channels or delay.
Consequently, fidelity must be established at two levels:
against independent electromagnetic simulations for the physics
model, and against measured received power for its use in larger
wireless scenes.

\section{\sysname{} Overview}
\label{sec:03}

As illustrated in Fig.~\ref{fig:canopytwin-system}, \sysname{} consists of three modules: a physics-based electromagnetic model, a learned canopy portal, and its integration with site-specific ray tracing. Motivated by prior studies of morphology-dependent vegetation scattering~\cite{karam1988vegetation,chiu2000branching,karam1992layered}, we represent each tree using a compact \canopystate{}, a set of descriptors that can be estimated from LiDAR measurements, tree inventories, and species-level trait databases. Given these properties and incident-wave conditions, \sysname{} predicts how the canopy divides incoming power among transmission, absorption, and scattering, as well as the directional distribution of scattered power. These predictions are then incorporated into ray tracing to simulate wireless propagation through canopies and generate site-specific coverage predictions.

During offline training, the \physicsmodelshort{} generates different microscopic \realizations{} of leaves and woody elements consistent with each canopy state and computes their electromagnetic responses (Sec.~\ref{sec:04}). We average these responses across realizations to obtain the representative power breakdown and angular scattering pattern for each canopy state and incident-wave condition. The resulting dataset is used to train the \learnedportal{}, a set of neural networks that maps the \canopystate{} and incident-wave parameters (i.e., frequency, incidence direction, and polarization) to the ensemble-averaged electromagnetic response (Sec.~\ref{sec:05}). Once trained, the portal predicts these responses without repeating the computationally expensive electromagnetic simulations.

During online inference, \sysname{} integrates the trained portal into \sionnart{} to model canopy interactions within a 3D wireless scene (Sec.~\ref{sec:06}). Each tree is assigned a canopy state based on its morphology. When a ray encounters a canopy, the portal predicts the power fractions and angular scattering pattern. The ray tracer uses these predictions to propagate the transmitted and scattered power through the scene, alongside conventional interactions with buildings, terrain, and other objects. This enables efficient canopy-aware wireless simulation without detailed foliage reconstruction or online electromagnetic computations. The following subsections describe each of these three modules in detail.

\subsection{Physics-Based Canopy Response Generation}
\label{sec:04}

\begin{figure}[t]
  \centering
  \includegraphics[width=\columnwidth]{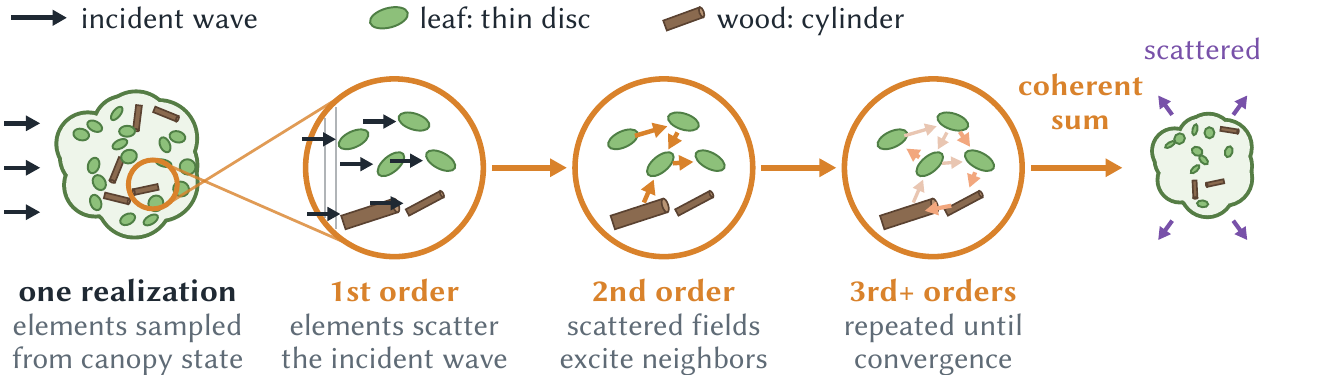}
  \caption{\relax\textbf{The \physicsmodelshort{} couples leaves and woody elements order by order.} The coherent sum of all orders gives the crown's far field and its power split.}
  \label{fig:physicsmodel}
  \Description{Pipeline of the physics model: a crown realization with leaves and woody elements is illuminated, scattering is computed order by order, and the orders are summed coherently into the scattered field.}
\end{figure}

Our \physicsmodelshort{} generates electromagnetic responses for diverse canopy structures and incident-wave conditions to train the \learnedportal{}. An incident wave interacts with leaves and woody elements, whose scattered fields can illuminate other elements and produce multiple scattering throughout the crown. Full-wave simulations can resolve these interactions but become computationally prohibitive for realistic canopies~\cite{bucci2005complexity,gu2022forest,jeong2025fhmstm}. To address this limitation, we develop a tractable alternative that combines analytical scattering models for individual elements with a reduced computation of their electromagnetic coupling. Fig.~\ref{fig:physicsmodel} illustrates the process.

\begin{table}[h]
\centering
\caption{\relax\textbf{Input canopy-state descriptors.} Ranges represent the 5th--95th percentiles.}
\vspace{-1em}
\label{tab:canopy-state-main}
\footnotesize
\setlength{\tabcolsep}{3pt}
\renewcommand{\arraystretch}{1.12}
\begin{tabular}{@{}>{\raggedright\arraybackslash}p{0.31\columnwidth}>{\raggedright\arraybackslash}p{0.24\columnwidth}>{\raggedright\arraybackslash}p{0.4\columnwidth}@{}}
\toprule
\relax\textbf{Descriptor} & \relax\textbf{Range in real trees} & \relax\textbf{Source}\\
\midrule
Crown radii $R_h,R_v$ & 1.1--9.3\,m & Urban-tree inventories~\cite{mcpherson2016utd,mcpherson2016utddata}\\
Leaf area density (LAD) & 0.18--1.05\,m$^2$\,m$^{-3}$ & Urban-tree leaf areas~\cite{mcpherson2016utddata}\\
Leaf radius $r_\ell$ & 1.9--7.8\,cm & Species leaf areas~\cite{benavides2021gentree,kleyer2008leda}\\
Leaf thickness $t_\ell$ & 0.11--0.23\,mm & Leaf anatomy~\cite{vile2005thickness,niinemets1999tilia,hladka2005beech}\\
Leaf inclination $\alpha_\ell,\beta_\ell$ & Mean angle 15--55$^\circ$ & Measured Beta laws~\cite{goel1984beta,chianucci2018leafangles}\\
Woody volume $\phi_w$ & 0.02--3.5\,L\,m$^{-3}$ & Laser-scanned street trees~\cite{yazdi2024treeml}\\
Woody-element radius $r_w$ & 1--50\,mm & Shoot radii and tree models~\cite{morales2024rtwig,raumonen2013qsm}\\
\bottomrule
\end{tabular}
\vspace{-2em}
\end{table}

\subsubsection{\textbf{Canopy Representation and Element-Level Scattering}}
\label{sec:teacher_inputs}
\label{sec:teacher_elements}

We represent each tree crown by a \canopystate{} $\mathbf c$ containing nine morphology descriptors (Table~\ref{tab:canopy-state-main}). Following established vegetation-scattering models~\cite{ulaby1990mimics,karam1992layered}, these descriptors characterize crown dimensions, foliage density, leaf geometry and orientation, and fine woody structure. They can be estimated from LiDAR, tree inventories, and species-level trait databases without reconstructing individual foliage elements. We approximate the crown as a spheroid with horizontal and vertical radii $R_h$ and $R_v$, while larger branches and trunks are represented separately in the ray-tracing scene.

Given $\mathbf c$, the \physicsmodelshort{} generates a microscopic canopy realization $g$ by distributing leaves and woody elements within the crown according to their prescribed sizes, densities, and orientations. Following conventional vegetation-scattering models~\cite{ulaby1990mimics,karam1992layered}, leaves are represented as thin dielectric discs and woody elements as finite dielectric cylinders, each assigned fixed, material-specific dielectric properties~\cite{ulaby1987dielectricII}. Different realizations share the same canopy descriptors but vary in the positions and orientations of individual elements, producing different electromagnetic responses.

The incident wave is specified by $\mathbf q=(f,\hat{\mathbf d}_{\mathrm{in}},p)$, where $f$ is the carrier frequency, $\hat{\mathbf d}_{\mathrm{in}}$ is the unit propagation direction, and $p\in\{\mathrm V,\mathrm H\}$ is the polarization. We express the incident direction using its polar angle $\theta_{\mathrm{in}}$ from the vertical and azimuth $\phi_{\mathrm{in}}$. Because the canopy's statistical structure is assumed to be rotationally symmetric around the vertical axis, its ensemble-averaged scattering response depends only on the incident polar angle, not the azimuth. We therefore compute the response at $\phi_{\mathrm{in}}=0$ and rotate the resulting scattering pattern to match the actual incident azimuth during ray tracing.

For each element, we compute its electromagnetic scattering response analytically without discretizing its geometry. For element $i$ at position $\mathbf r_i$, the far-field scattered electric field is
\begin{equation}
\relax\mathbf E^{s}_i(\mathbf r)=
\frac{e^{jk_0|\mathbf r-\mathbf r_i|}}
{|\mathbf r-\mathbf r_i|}
\,\mathbf S_i(\hat{\mathbf d}_{\mathrm{out}},
\hat{\mathbf d}_{\mathrm{in}})
\,\mathbf E(\mathbf r_i),
\qquad
\hat{\mathbf d}_{\mathrm{out}}=
\frac{\mathbf r-\mathbf r_i}{|\mathbf r-\mathbf r_i|},
\label{eq:element_ff}
\end{equation}
where $k_0=2\pi f/c$ is the free-space wavenumber, $\hat{\mathbf d}_{\mathrm{out}}$ is the outgoing scattering direction, and $\mathbf E(\mathbf r_i)$ is the field illuminating the element. The $2\times2$ scattering matrix $\mathbf S_i$ captures the polarization-dependent response of each element for the specified incoming and outgoing directions. We use thin-sheet scattering for leaves~\cite{koh2005thindisks} and finite-cylinder approximations for woody elements~\cite{karam1988vegetation}. Their analytical formulations and validation against full-wave simulations are detailed in App.~\ref{app:elements}.

\subsubsection{\textbf{Efficient Multiple-Scattering Computation}}
\label{sec:teacher_coupling}

Each canopy element receives both the external incident wave and fields scattered by other elements. To capture these successive interactions, we use the Foldy--Lax formulation~\cite{foldy1945multiple,lax1951multiple,tsang2001vol3}, retaining the complex fields exchanged among elements.
We solve the interactions iteratively by scattering order. The first order represents scattering of the external incident wave, while subsequent orders account for fields scattered between elements. At order $n+1$, the field propagated from element $i$ to element $j$ is
\begin{equation}
\relax\mathbf b^{(n+1)}_{j\leftarrow i}
=
\frac{e^{jk_0r_{ij}}}{r_{ij}}
\sum_c
\mathbf S_i(\hat{\mathbf d}_{ij},\hat{\mathbf d}_{ic})
\,\mathbf b^{(n)}_{ic},
\label{eq:teacher_order}
\end{equation}

where $r_{ij}=|\mathbf r_j-\mathbf r_i|$ is the distance between elements, and $\hat{\mathbf d}_{ij}=(\mathbf r_j-\mathbf r_i)/r_{ij}$ is the propagation direction from $i$ to $j$. Here, $\mathbf b^{(n)}_{ic}$ is the field arriving at element $i$ along direction $\hat{\mathbf d}_{ic}$ at order $n$. The scattering matrix $\mathbf S_i$, defined in Sec.~\ref{sec:teacher_elements}, determines how each incoming field is scattered toward element $j$. We coherently sum the scattering orders to obtain the crown's electromagnetic response (App.~\ref{app:coupling_math}).
Directly evaluating these interactions requires $O(N_e^3)$ operations per order for $N_e$ elements. To reduce this cost, we factorize each element's scattering matrix using spatial modes:
\begin{equation}
\relax\mathbf S_i(\hat{\mathbf d}_{\mathrm{out}},
\hat{\mathbf d}_{\mathrm{in}})
\approx
\sum_{m=1}^{K}
\mathbf u_{im}(\hat{\mathbf d}_{\mathrm{out}})
\,\mathbf v_{im}(\hat{\mathbf d}_{\mathrm{in}})^{\top},
\label{eq:modal}
\end{equation}
where $K$ is the number of retained modes, $\mathbf v_{im}$ describes how an incoming wave excites mode $m$, and $\mathbf u_{im}$ describes the field radiated by that mode in the outgoing direction. We use Zernike modes for leaves and combined Zernike--Legendre modes for woody elements~\cite{zernike1934,janssen2002enz,abramowitz1964}, much as a Fourier expansion represents a signal by a few coefficients (App.~\ref{app:reduction}).
This factorization combines incoming contributions into modal amplitudes before computing outgoing fields, reducing the per-order complexity from $O(N_e^3)$ to $O(N_e^2K)$. We further reuse geometry-dependent calculations and parallelize the solver on a GPU, enabling simulations of crowns containing tens of thousands of elements.

Our coupling formulation uses far-field interactions between elements and neglects near-field terms. For a representative LAD of 0.5\,m$^2$\,m$^{-3}$, the mean nearest-neighbor distance is approximately 13\,cm. We evaluate the accuracy of this approximation against independent full-wave simulations (Sec.~\ref{sec:07_r1} and App.~\ref{app:coupling_regime}).

\subsubsection{\textbf{Canopy Response and Training Labels}}
\label{sec:teacher_fields}

The multiple-scattering solver combines the electromagnetic fields from individual leaves and woody elements to compute the canopy's overall scattering and absorption. We convert these results into a \canopyresponse{} consisting of two components: the fractions of incident power transmitted ($\eta_T$), absorbed ($\eta_A$), and scattered ($\eta_S$), and the angular distribution of scattered power ($P_b$).

To obtain these quantities, we divide the outgoing directions into equal-area angular bins using HEALPix~\cite{gorski2005healpix}. The scattered power in each bin is computed from the canopy's far-field response and normalized by the incident power on its projected area. We treat scattering within a narrow forward cone around the incident direction as transmitted power, while scattering outside this cone contributes to $\eta_S$. The absorbed fraction $\eta_A$ is computed from the power absorbed by individual elements, and the remaining power is assigned to $\eta_T$ (App.~\ref{app:response-contract}).

Since multiple microscopic realizations can share the same \canopystate{}, we average their power responses to obtain representative canopy behavior. The power fractions are averaged directly, while the angular scattering distribution $P_b$ is obtained by averaging the scattered power in each outgoing direction and normalizing by the total scattered power. The resulting response satisfies

\begin{equation}
\eta_T+\eta_A+\eta_S=1,\qquad
P_b\geq0,\qquad
\sum_{b}P_b=1.
\label{eq:contract}
\end{equation}

These ensemble-averaged responses serve as training labels for the \learnedportal{}, allowing it to predict the canopy's power breakdown and directional scattering pattern without resolving individual \realizations{}.

\subsubsection{\textbf{Canopy Response Dataset}}
\label{sec:teacher_labels}

\begin{table}[t]
\centering
\caption{\relax\textbf{Canopy-response dataset.} A cell represents one canopy state at one frequency.}
\label{tab:ledger}
\footnotesize
\setlength{\tabcolsep}{3pt}
\renewcommand{\arraystretch}{1.08}
\begin{tabular}{@{}>{\raggedright\arraybackslash}p{0.43\columnwidth}>{\raggedright\arraybackslash}p{0.52\columnwidth}@{}}
\toprule
Canopy states & 753, across 10 broadleaf species\\
Crown radius $R_{\mathrm{eq}}$ & 0.5--3.5\,m; 4--5\,m for testing\\
Frequencies & 1.9, 2.4, 3.5, 5.8\,GHz\\
Incident waves & $0^\circ$--$88^\circ$, V/H polarization\\
State--frequency cells & 1,064\\
Realization--query records & 77,994\\
\midrule
Training / validation states & 436 / 97\\
Unseen-state test & 95 states\\
Held-out species & 92 states, \emph{Acer platanoides}\\
Larger-crown test & 16 states (4--5\,m)\\
Held-out frequencies & 1.9 and 3.5\,GHz\\
\bottomrule
\end{tabular}
\end{table}

We generate 753 \canopystates{} from morphological traits of ten broadleaf species (Table~\ref{tab:ledger}). The dataset covers equivalent crown radii $R_{\mathrm{eq}}=(R_h^2R_v)^{1/3}$ of 0.5--3.5\,m, with larger crowns reserved for testing. We simulate multiple realizations, incidence angles, and polarizations across four frequency bands, producing 1,064 state--frequency cells and 77,994 realization--query records.

We partition the dataset by \canopystate{}, keeping all realizations and incident-wave queries associated with each state within the same split. Training uses responses at 2.4 and 5.8\,GHz, while evaluation includes unseen canopy states, a held-out species, larger crowns, and two held-out frequencies (1.9 and 3.5\,GHz). Additional dataset construction and sampling details are provided in App.~\ref{app:corpus}.

\subsection{Learning the Canopy Portal}
\label{sec:05}

\begin{figure}[t]
  \centering
  \includegraphics[width=\columnwidth]{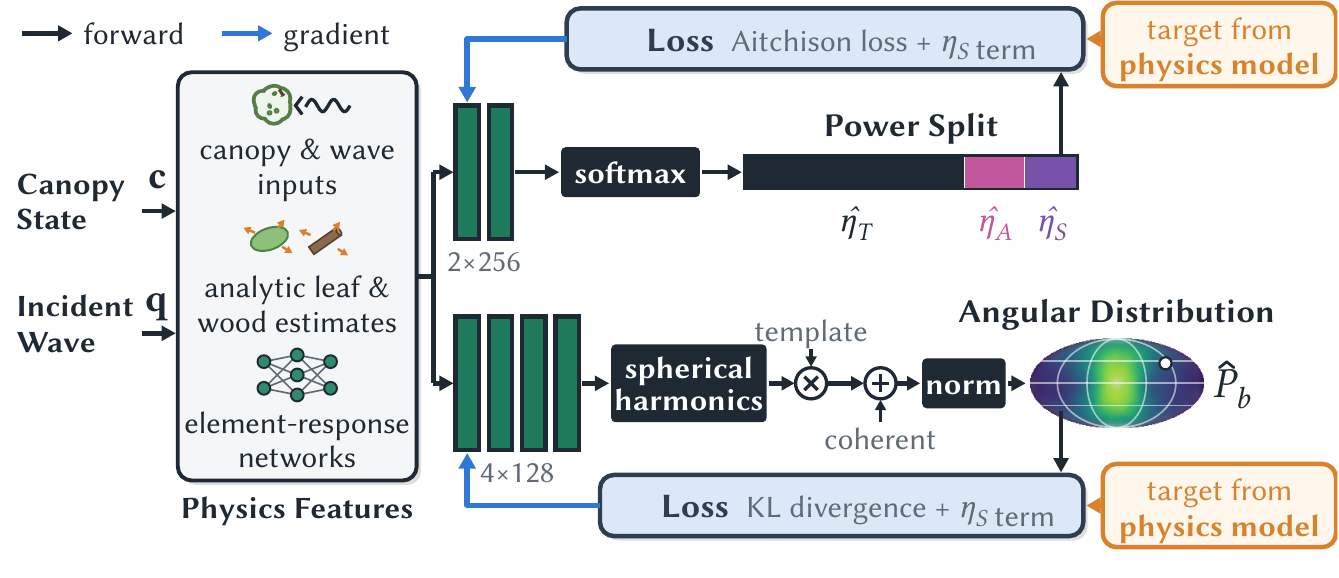}
  \caption{\relax\textbf{Learned canopy portal architecture.}}
  \label{fig:portal-arch}
  \Description{Architecture of the learned canopy portal: canopy state and incident wave feed physics features into a power network with a softmax output and a pattern network with spherical harmonics, a template and a coherent term, each trained against physics-model targets.}
\end{figure}

\sysname{}'s \physicsmodelshort{} provides accurate canopy responses but remains too expensive to evaluate repeatedly during ray tracing. To address this, \sysname{} learns a \learnedportal{} that maps the canopy state $\mathbf c$ and incident-wave query $\mathbf q$ to the ensemble-averaged power fractions ($\eta_T,\eta_A,\eta_S$) and directional scattering distribution $P_b$. The portal uses two complementary predictors~(Fig.~\ref{fig:portal-arch}): one estimates how incident power is divided among transmission, absorption, and scattering, while the other predicts where the scattered power propagates.

\subsubsection{\textbf{Physics-Guided Response Prediction}}
\label{sec:portal-physics}

Foliage attenuation depends on how much material the wave crosses, while scattering also depends on leaf orientation, element size relative to wavelength, polarization, and dielectric properties. We begin with 19 inputs describing the canopy and incident wave, including electrical sizes and a simple estimate of leaf loading along the propagation direction:
\begin{equation}
\label{eq:portal-leaf-loading}
\tau_\ell^{(0)}=\frac{\mathrm{LAD}}{2}\frac{V}{A_{\mathrm{proj}}}.
\end{equation}
Here, $\mathrm{LAD}$ is the leaf area per unit crown volume, $V$ is crown volume, and $V/A_{\mathrm{proj}}$ is the average distance through the crown for the given incident direction. The factor $1/2$ approximates the projected area of randomly oriented leaves. We add 21 physics-guided features: 17 analytical estimates of forward propagation, absorption, and scattering by individual leaves and woody elements, plus four estimates from inexpensive element-response networks. These account for orientation and electromagnetic properties that the simple loading estimate omits. None requires a microscopic canopy realization or a coupled-scattering solve. The network learns the remaining effects from the \physicsmodelshort{} responses.

The power-fraction predictor produces four nonnegative components: absorption, residual forward transmission, near-forward scattering, and off-forward scattering. A softmax normalizes them to sum to one. The two forward components form $\widehat{\eta}_T$; the others give $\widehat{\eta}_A$ and $\widehat{\eta}_S$. This follows the forward-cone definition used to generate the training labels, so that near-forward scattering is not counted again as a scattered ray. Since transmission often dominates, we train on the relative sizes of these components and place additional emphasis on errors in the weaker scattered component.

The power fractions determine how much energy is scattered, but not where it travels. A second network predicts the directional pattern using a template calculated from the scattering of individual leaves and woody elements. Spherical harmonics, which describe angular variation on a sphere much as Fourier modes describe variation along a line, let the network adjust the broad shape of this template with a small number of coefficients. A separate coherent-scattering template captures the narrow pattern close to the forward direction that these modes cannot easily represent. We combine the two components, exclude directions inside the forward cone already counted as transmission, and normalize the remaining angular power to obtain $\widehat P_b$.

The \learnedportal{} therefore predicts the power fractions $(\widehat\eta_T,\widehat\eta_A,\widehat\eta_S)$ and angular distribution $\widehat P_b$ from the canopy state $\mathbf c$ and incident-wave query $\mathbf q$. The fraction of incident power scattered into angular bin $b$ is
\begin{equation}
\label{eq:portal-angular}
\widehat\eta_S\widehat P_b,
\qquad
\sum_b \widehat P_b=1,
\quad \widehat P_b\geq0.
\end{equation}
This ensures that the directional scattering prediction is consistent with the total scattered power predicted by the portal.

\subsubsection{\textbf{Training and Generalization}}
\label{sec:portal-training}
We train the power and angular predictors using the ensemble-averaged responses generated by the \physicsmodelshort{} (Sec.~\ref{sec:teacher_labels}). The training objectives jointly emphasize accurate power fractions and directional scattering patterns, with particular attention to the weaker scattered component. We average predictions from independently trained models to improve stability. Additional architectural details, training objectives, and hyperparameters are provided in App.~\ref{app:d}.

\subsection{Integrating \sysname{} with Ray Tracing}
\label{sec:06}

The \learnedportal{} predicts the aggregate electromagnetic response of an entire canopy, while ray tracing requires modeling interactions with individual rays passing through different parts of the crown. For example, a ray crossing the center encounters more foliage than one passing near the edge. Applying the same canopy-level response to both would therefore introduce errors. To address this, we integrate \sysname{} into \sionnart{}~\cite{sionna2025technical} by converting the learned canopy response into path-dependent attenuation and directional scattering. This allows the ray tracer to account for canopy interactions while retaining conventional propagation through the surrounding environment.

\subsubsection{\textbf{Path-Dependent Canopy Attenuation}}
\label{sec:ray-transport}

We represent each canopy as a spheroidal volume and determine the distance $L$ that an incoming ray travels through it, referred to as the \emph{chord length}. The canopy boundary is used only to determine ray intersections and does not introduce artificial reflections. For a given incident direction, the portal predicts transmission averaged across the crown, while the ray tracer must attenuate each individual path. We choose the attenuation coefficient $\mu$ so that the exponential losses along the different chord lengths reproduce this average:
\begin{equation}
\label{eq:crown-to-ray}
T(L)=\exp(-\mu L),
\qquad
\left\langle T(L)\right\rangle_{\mathrm{crown}}
=\widehat\eta_T.
\end{equation}
Here, the average is over the crown's projected area; the implementation also accounts for any padding of the ray-interaction volume. Thus, a ray crossing the center loses more power than one passing near the edge.

\subsubsection{\textbf{Directional Scattering and Ray Propagation}}
\label{sec:ray-scattering}

To integrate the \learnedportal{} into \sionnart{}, we represent each canopy as a spheroidal volume associated with its canopy state. The volume serves as an interaction region rather than a conventional reflecting surface. When a ray intersects the canopy, \sionnart{} determines its entry and exit points and looks up the precomputed portal response for the canopy state and incidence. The portal's predicted transmission fraction $\widehat\eta_T$ sets the attenuation coefficient $\mu$ in Eq.~\eqref{eq:crown-to-ray}, which determines the forward power over the ray's chord length. Of the power removed along that chord, the fraction $\widehat\eta_S/(\widehat\eta_A+\widehat\eta_S)$ is scattered and the remainder is absorbed.

The forward ray continues along its original direction with the attenuation above. For radio maps, the solver places scattering points along the traversed chord and samples outgoing directions from $\widehat P_b$. Each sampled ray is weighted by the predicted power in its direction divided by the probability of sampling that direction, so sampling does not concentrate all scattered power into one ray. The default is one sampled direction per scattering point, with more samples reducing sampling variance at additional cost. For specified receivers, the solver instead evaluates the predicted pattern directly toward each visible receiver, without relying on a scattered ray hitting it by chance.

Forward paths follow \sionnart{}'s usual scene interactions. Scattered contributions account for visibility, geometric spreading, and attenuation by intervening canopies. Unlike attenuation-only models, this allows canopy-scattered power to reach receivers outside the original propagation path. Since the portal predicts ensemble-averaged power rather than complex fields, canopy-scattered contributions are combined in the power domain without reconstructing their phase.

\section{Implementation}
\label{sec:impl}

\begin{figure*}[t]
\centering
\widerow{\begin{subfigure}[t]{0.19\linewidth}\centering\includegraphics[width=\linewidth]{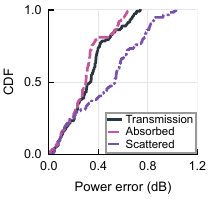}\caption{Power error}\end{subfigure}\hfill
\begin{subfigure}[t]{0.19\linewidth}\centering\includegraphics[width=\linewidth]{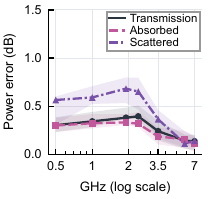}\caption{Error vs.\ frequency}\end{subfigure}\hfill
\begin{subfigure}[t]{0.19\linewidth}\centering\includegraphics[width=\linewidth]{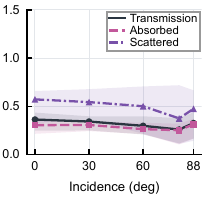}\caption{Error vs.\ incidence}\end{subfigure}\hfill
\begin{subfigure}[t]{0.19\linewidth}\centering\includegraphics[width=\linewidth]{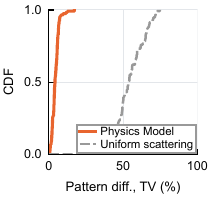}\caption{Pattern error}\end{subfigure}\hfill
\begin{subfigure}[t]{0.235\linewidth}\centering\includegraphics[width=\linewidth]{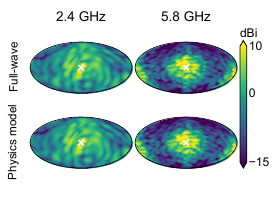}\caption{Example patterns}\end{subfigure}}

\caption{
\relax\textbf{The \physicsmodelshort{} closely reproduces
full-wave power and directional scattering.}
Across the evaluated configurations, median errors in
transmission, absorbed, and scattered power are 0.34, 0.30, and 0.53\,dB, respectively. The median directional-pattern
difference is 4.2\,\%, compared with 54\,\% for
uniform scattering.
}

\label{fig:r1-teacher}
\label{fig:r1-sens}

\end{figure*}

\relax\textbf{Models.} We implement the \physicsmodelshort{} in PyTorch and run it on NVIDIA RTX A6000 and A100 GPUs. The full-wave reference is the discrete-dipole solver ADDA~\cite{yurkin2011adda}, run with MPI on 16 CPU cores. The power network of the \learnedportal{} has two hidden layers of 256 units and its pattern network four hidden layers of 128 units, in ensembles of seven and three networks. The power network reads the 19 raw inputs and 21 physics-guided features, and the pattern network reads the raw inputs only. The baselines are ridge regression, an MLP of width 128, and DeepONet~\cite{lu2021deeponet}.

\relax\textbf{Ray tracing.} We add the rule of Sec.~\ref{sec:06} to \sionnart{} 2.2.0~\cite{hoydis2023sionnart} as a native interaction of spheroidal crowns. For each \canopystate{} and frequency, the portal is queried once at ten incidence angles and both polarizations, and every ray interpolates these responses. Scattered power adds incoherently, and a bridge between PyTorch and Dr.Jit carries gradients from received power to the canopy descriptors.

\relax\textbf{Public data.} The field study uses the public AERPAW UAV measurements~\cite{dickerson2025aerpawdata}. Crown positions and sizes come from the 2024 North Carolina airborne LiDAR~\cite{ncsdd2024lidar}, leaf area index from Sentinel-2~\cite{drusch2012sentinel2} with the correction of Fernandes et al.~\cite{fernandes2023s2lai}, woody content from TreeMap 2022~\cite{houtman2025treemap} and allometry~\cite{jenkins2003biomass}, and leaf traits from species databases (Sec.~\ref{sec:07_headline}). The campus scene of Sec.~\ref{sec:downstream} uses USGS 3DEP LiDAR~\cite{usgs3dep} and OpenStreetMap building footprints~\cite{osm2026}. \sionnart{} traces the paths without trees, and a terrain profile adds knife-edge diffraction~\cite{ituP526} equally for every model.

\section{Evaluation}
\label{sec:eval}

We evaluate \sysname{} at three levels: agreement of the \physicsmodelshort{} with full-wave simulation, accuracy of the \learnedportal{} on held-out canopies, and received-power prediction against field measurements. We then examine computational cost and canopy-response sensitivity.

 \subsection{Evaluation Setup}
 \label{sec:07_setup}
\noindent\textbf{Baselines.}
We validate the \physicsmodelshort{} against ADDA~\cite{yurkin2011adda}, an independent full-wave electromagnetic solver. For the \learnedportal{}, we compare against DeepONet~\cite{lu2021deeponet}, ridge regression, and MLPs, using the same training and test partitions. For end-to-end wireless propagation, we compare \sysname{} against tree-free ray tracing, Weissberger's foliage-loss model~\cite{weissberger1982trees}, and the radiative-energy-transfer (RET) and empirical models of ITU-R P.833~\cite{ituP833}. All field baselines use the same scene geometry and terrain-diffraction correction.

\noindent\textbf{Accuracy metrics.}
We evaluate electromagnetic accuracy using errors in the transmitted, absorbed, and scattered power fractions ($\eta_T,\eta_A,\eta_S$), as defined in Sec.~\ref{sec:teacher_fields}. Directional scattering accuracy is measured using total variation (TV) distance between the predicted and reference angular distributions:
\begin{equation}
\mathrm{TV}=\frac{1}{2}\sum_b|\widehat P_b-P_b|.
\end{equation}
TV ranges from 0 for identical distributions to 1 for completely different distributions. For field measurements, we report median absolute received-signal-strength (RSS) error in dB and the percentage of predictions within 6\,dB of measurements.

\noindent\textbf{Reporting.}
We average errors across incident-wave queries for each canopy state and report medians across states. For power-fraction predictions, we report errors in dB, while directional scattering errors are reported as TV percentages. The power-split error is the mean of the dB errors of $\eta_T$, $\eta_A$, and $\eta_S$. Computational efficiency is evaluated through runtime for the physics model, neural inference time for the portal, and scene-level simulation runtime for ray tracing.

\begin{figure*}[t]
\centering
\widerow{
\begin{subfigure}[t]{0.19\linewidth}\centering\includegraphics[width=\linewidth]{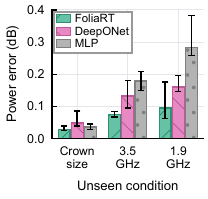}\caption{All test sets}\end{subfigure}\hfill
\begin{subfigure}[t]{0.19\linewidth}\centering\includegraphics[width=\linewidth]{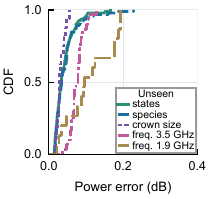}\caption{Power per test set}\end{subfigure}\hfill
\begin{subfigure}[t]{0.19\linewidth}\centering\includegraphics[width=\linewidth]{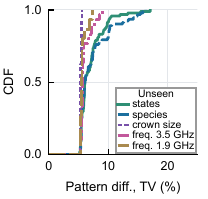}\caption{Pattern per test set}\end{subfigure}\hfill
\begin{subfigure}[t]{0.19\linewidth}\centering\includegraphics[width=\linewidth]{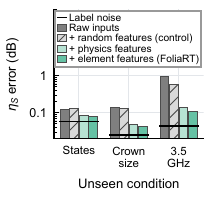}\caption{Feature ablation}\end{subfigure}\hfill
\begin{subfigure}[t]{0.21\linewidth}\centering\includegraphics[width=\linewidth]{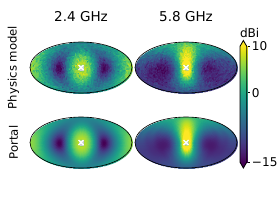}\caption{Example patterns}\end{subfigure}
}

\caption{
\relax\textbf{The \learnedportal{} accurately reproduces the \physicsmodelshort{} on unseen canopies.}
Across five held-out test sets, the portal maintains low power-split error (b) and 5.4--6.1\,\% median directional-pattern error (c). Physics-guided features are particularly important at unseen frequencies, reducing scattered-power error at 3.5\,GHz from 0.95 to 0.11\,dB (d).
}

\label{fig:r3-portal}
\label{fig:r3-examples}
\label{fig:portal-ablation}

\end{figure*}

\subsection{Physics Model Validation}
\label{sec:07_r1}

We validate the \physicsmodelshort{} against ADDA~\cite{yurkin2011adda}, an independent full-wave electromagnetic solver, to establish the fidelity of the training data generated for the \learnedportal{}. We consider two densely populated crowns with radii of 0.25 and 0.45\,m, covering 116 configurations across 0.5--7\,GHz, incidence angles from $0^\circ$ to $88^\circ$, and both polarizations.

\noindent\textbf{Accurate power breakdown.}
The \physicsmodelshort{} closely reproduces how incident power is divided among transmission, absorption, and scattering (Fig.~\ref{fig:r1-teacher}a). Compared with ADDA, the median errors are only 0.34, 0.30, and 0.53\,dB, respectively, with errors generally remaining within 1\,dB. These differences are comparable to the 0.3--0.4\,dB discretization uncertainty observed for woody elements in the full-wave reference (App.~\ref{app:elements}). This agreement supports using the physics model to generate physically grounded power-response labels.

\noindent\textbf{Preserving directional scattering.}
Predicting the total scattered power is insufficient if the model redistributes it into incorrect directions. As shown in Fig.~\ref{fig:r1-teacher}d, the \physicsmodelshort{} achieves a median total variation (TV) distance of 4.2\,\% from ADDA, compared with 54\,\% for uniform scattering. The example patterns at 2.4 and 5.8\,GHz (Fig.~\ref{fig:r1-teacher}e) further show that the model captures the angular structure of scattering, which is essential for predicting where canopy-scattered signals may propagate in a wireless scene.

\noindent\textbf{Robustness across incident-wave conditions.}
Figs.~\ref{fig:r1-teacher}b and~\ref{fig:r1-teacher}c show that the agreement is maintained across the evaluated frequencies and incidence angles. The median scattered-power error decreases from approximately 0.6\,dB below 2.5\,GHz to 0.1\,dB at 5.8 and 7\,GHz, with relatively little sensitivity to incidence angle. These results establish the accuracy of the reduced electromagnetic approximation over the tested conditions, providing the basis for generating training responses for larger crowns that are computationally impractical to validate using full-wave simulations.

\subsection{Neural Canopy Portal Accuracy}
\label{sec:07_r3}

We evaluate how accurately the \learnedportal{} reproduces the \physicsmodelshort{} across five held-out test sets (Table~\ref{tab:ledger}), including unseen canopy states, species, crown sizes, and operating frequencies.

\noindent\textbf{Generalization across canopy and RF conditions.}
Fig.~\ref{fig:r3-portal}a shows that the learned portal consistently outperforms conventional learning baselines, with the largest improvements under unseen operating frequencies. While all models perform well on unseen crown sizes, the portal reduces power-split error by approximately 40\,\% compared with DeepONet and over 50\,\% compared with the MLP at held-out frequencies. This improvement is particularly important because changes in frequency alter the electromagnetic response of individual foliage elements. The portal's physics-guided features help capture this dependence without requiring new training data at each frequency. Within the training bands, the portal maintains a median error below 0.04\,dB across unseen canopy states, species, and crown sizes (Fig.~\ref{fig:r3-portal}b).

\noindent\textbf{Directional scattering accuracy.}
Beyond predicting the total scattered power, the portal must preserve its angular distribution to determine where scattered signals propagate. Across all five test sets, the portal achieves a median total variation (TV) distance of 5.4--6.1\,\% relative to the physics model, substantially lower than the 34\,\% error of isotropic scattering (Fig.~\ref{fig:r3-portal}c). The example patterns in Fig.~\ref{fig:r3-portal}e further show that the portal preserves the dominant scattering lobes. This demonstrates that the learned representation captures not only how much power is scattered but also its directional structure. Against real field measurements of a full-size oak from prior work~\cite{dejong2004tree}, the portal also reproduces, after a single level offset, the measured angular pattern of the scattered power within 1.3\,dB, with and without leaves (Fig.~\ref{fig:dejong}).

\noindent\textbf{Importance of physics-guided features.}
To isolate the contribution of the input representation, we progressively remove groups of physics-guided features while keeping the neural architecture unchanged (Fig.~\ref{fig:r3-portal}d). Their benefit is most pronounced at unseen frequencies: at 3.5\,GHz, removing all physics features increases mean scattered-power error from 0.11 to 0.95\,dB, while replacing them with random features still yields 0.57\,dB error. Removing only the element-level features produces a smaller increase to 0.14\,dB, indicating that multiple physics-based estimates contribute to generalization. The features also improve accuracy on larger crowns, reducing error from 0.14 to 0.04\,dB, close to the 0.03\,dB label-variability floor, the error a perfect model would show because each label averages only a few realizations. These results demonstrate that physics-guided inputs are particularly valuable for predicting canopy responses outside the training conditions.

\subsection{End-to-End Wireless Propagation Accuracy}
\label{sec:07_headline}
\label{sec:08}

We evaluate whether \sysname{} improves wireless propagation predictions in real vegetation environments using publicly available measurements from the AERPAW testbed~\cite{marojevic2020aerpaw,dickerson2025aerpawdata}. Unlike the preceding evaluations against simulated electromagnetic responses, this experiment measures the practical benefit of incorporating canopy transmission and directional scattering into site-specific ray tracing.

\begin{figure}[t]
\centering
\begin{subfigure}[t]{0.49\columnwidth}\centering\includegraphics[width=\linewidth]{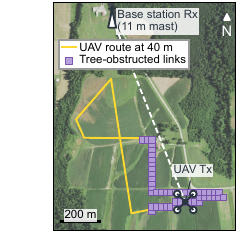}\caption{AERPAW measurement site}\end{subfigure}\hfill
\begin{subfigure}[t]{0.49\columnwidth}\centering\includegraphics[width=\linewidth]{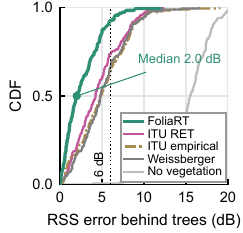}\caption{Overall RSS prediction error}\end{subfigure}\\[3pt]
\begin{subfigure}[t]{0.49\columnwidth}\centering\includegraphics[width=\linewidth]{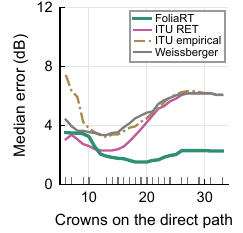}\caption{Error vs. intervening crowns}\end{subfigure}\hfill
\begin{subfigure}[t]{0.49\columnwidth}\centering\includegraphics[width=\linewidth]{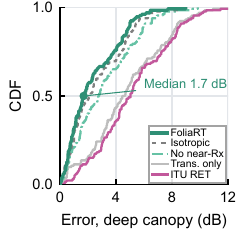}\caption{	Scattering ablation in deep canopy}\end{subfigure}

\caption{
\relax\textbf{\sysname{} improves received-power prediction in real vegetation environments.}
}

\label{fig:field}
\label{fig:field-site}

\end{figure}

\relax\textbf{Experimental setup.}
The dataset contains measurements of a 3.32\,GHz radio link between a UAV-mounted transmitter and a fixed ground receiver. The UAV flew over a wooded area at an altitude of 40\,m, with link distances ranging from 320\,m to 1.1\,km (Fig.~\ref{fig:field}a). We estimate received power using matched filtering and aggregate measurements into 25\,m route segments to reduce measurement variability and account for positioning uncertainty. Our evaluation includes 186 observations from 47 tree-obstructed segments across two flights and two receiver channels.

We reconstruct 33,042 tree crowns from airborne LiDAR and estimate their morphology using satellite-derived leaf area index, species-level leaf traits, and allometric models~\cite{benavides2021gentree,chianucci2018leafangles,vile2005thickness,jenkins2003biomass}. Importantly, these canopy properties are estimated independently of the radio measurements. This allows us to evaluate whether the learned portal generalizes to real trees at 3.32\,GHz, a frequency excluded from training.

\noindent\textbf{Comparison methodology.}
We compare \sysname{} against tree-free ray tracing (\noveg{}), Weissberger's foliage-loss model~\cite{weissberger1982trees}, and the radiative-energy-transfer (RET) and empirical models of ITU-R P.833~\cite{ituP833}. All methods use the same underlying propagation paths, scene geometry, and knife-edge diffraction correction~\cite{ituP526}. Unlike the attenuation-based baselines, \sysname{} also accounts for additional paths created by directional canopy scattering.
To ensure a fair comparison, we calibrate radio hardware offsets using 27 unobstructed route segments for each flight and receiver channel, applying the same offsets to all methods. No vegetation parameters are calibrated using the tree-obstructed measurements. Additional implementation details are provided in App.~\ref{app:field}.

\noindent\textbf{Improved received-power prediction.}
Fig.~\ref{fig:field}b shows that \sysname{} achieves a median absolute received-power error of 2.0\,dB, compared with 4.2\,dB for ITU RET, 4.8\,dB for ITU empirical and Weissberger, and 15.5\,dB without vegetation modeling. This represents a 53\,\% reduction in median error relative to the strongest vegetation baseline. Moreover, 92\,\% of \sysname{} predictions fall within 6\,dB of measurements, compared with 74\,\% for ITU RET. A paired comparison confirms a median improvement of 2.76\,dB (95\,\% interval: 2.03--3.29\,dB).

\begin{figure}[t]
\centering
\begin{subfigure}[t]{0.49\columnwidth}\centering\includegraphics[width=\linewidth]{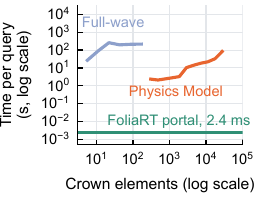}\caption{Canopy-response cost}\end{subfigure}\hfill
\begin{subfigure}[t]{0.49\columnwidth}\centering\includegraphics[width=\linewidth]{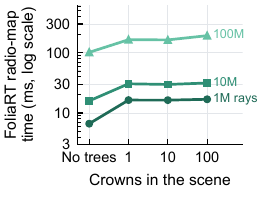}\caption{Ray-tracing overhead}\end{subfigure}
\caption{\relax\textbf{Computational cost.} \sysname{} answers a canopy query in milliseconds (a) and adds about 10\,ms to a radio map of $10^6$ rays with 100 crowns (b).}
\label{fig:r4-cost}
\Description{Left: time per query against elements per crown for full-wave, physics model and portal. Right: radio-map time against the number of crowns, for one, ten and one hundred million rays.}
\end{figure}

\begin{figure*}[t]
\centering
\widerow{%
\begin{minipage}[t]{0.24\linewidth}\centering\includegraphics[width=\linewidth]{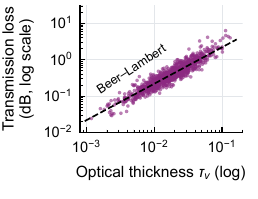}
\caption{\relax\textbf{Transmission follows optical thickness.}}\label{fig:r2-depth}\end{minipage}\hfill
\begin{minipage}[t]{0.24\linewidth}\centering\includegraphics[width=\linewidth]{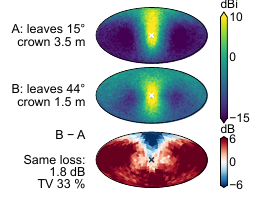}
\caption{\relax\textbf{Equal loss, different scattering.}}\label{fig:r2-pair}\end{minipage}\hfill
\begin{minipage}[t]{0.24\linewidth}\centering\includegraphics[width=\linewidth]{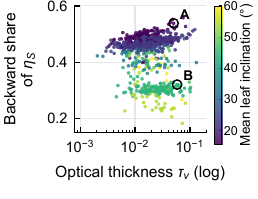}
\caption{\relax\textbf{Leaf inclination steers scattering.}}\label{fig:r2-back}\end{minipage}\hfill
\begin{minipage}[t]{0.24\linewidth}\centering\includegraphics[width=\linewidth]{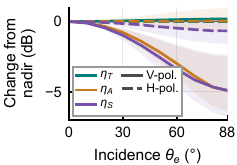}
\caption{\relax\textbf{Incidence and polarization change the power split.}}\label{fig:incidence-ablation}\end{minipage}}
\Description{Transmission loss against optical thickness with a Beer-Lambert line; two crowns with the same loss but different scattering patterns; backward share of scattered power against optical thickness, coloured by mean leaf inclination; change of the transmitted, absorbed and scattered fractions with incidence angle for V and H polarization.}
\end{figure*}

The advantage becomes more pronounced as vegetation obstruction increases (Fig.~\ref{fig:field}c). For links crossing at least 22 crowns, \sysname{} reduces median error to 2.3\,dB, compared with 6.1--6.3\,dB for attenuation-based models. This suggests that the benefit of modeling canopy interactions accumulates along propagation paths, where simplified foliage-loss approximations become increasingly inaccurate.

\begin{figure}[t]
\centering
\begin{minipage}[t]{0.485\columnwidth}\centering\includegraphics[width=\linewidth]{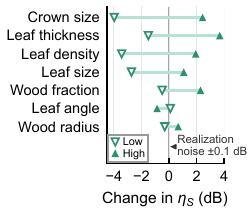}
\caption{\relax\textbf{Descriptors, not realizations, set the scattered power.}}\label{fig:descriptors}\end{minipage}\hfill
\begin{minipage}[t]{0.485\columnwidth}\centering\includegraphics[width=\linewidth]{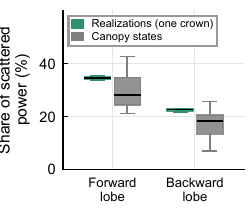}
\caption{\relax\textbf{Realizations barely change where power scatters.}}\label{fig:realizations}\end{minipage}
\Description{Left: change of the scattered fraction for the low and high end of seven canopy descriptors, all far outside a narrow grey band of realization noise. Right: scattering gain against scattering angle for 20 realizations of a crown and for their mean.}
\end{figure}

\noindent\textbf{Importance of directional scattering.}
To isolate the contribution of scattering, we compare three variants of \sysname{}: transmission only, isotropic scattering, and learned directional scattering. Their median received-power errors are 3.9, 2.4, and 2.0\,dB, respectively. Accounting for scattered power reduces error by 49\,\% compared with transmission alone, while modeling its directional distribution provides a further 16\,\% improvement over isotropic scattering.

These gains are particularly evident for links traversing more than 100\,m of canopy (Fig.~\ref{fig:field}d). For these heavily obstructed links, directional scattering reduces median error by 63\,\% relative to transmission only and 21\,\% relative to isotropic scattering. Removing scattering contributions from crowns within 50\,m of the receiver increases median error from 1.7 to 2.8\,dB, indicating that nearby canopy scattering plays an important role in delivering power to obstructed receivers. These results demonstrate that accurately modeling both canopy attenuation and directional scattering improves site-specific wireless propagation prediction, particularly in vegetation-dense environments.

\subsection{Computational Efficiency}
\label{sec:07_r4}

\noindent\textbf{Efficient canopy-response inference.}
The main computational advantage of \sysname{} comes from separating offline electromagnetic modeling from online inference. Full-wave simulation requires minutes even for small crowns, while the \physicsmodelshort{} takes up to 83\,s for larger crowns. In contrast, the learned portal predicts canopy responses in just 2.4\,ms per batched query, achieving approximately $35{,}000\times$ speedup over the physics model (Fig.~\ref{fig:r4-cost}a). This makes detailed directional canopy responses practical for repeated queries during wireless simulation.

\noindent\textbf{Scalability in ray tracing.}
The benefit extends to scene-scale simulation, where many rays may interact with the same canopy. By reusing learned canopy responses across ray encounters, \sysname{} avoids repeated neural inference. On an RTX A6000, simulating a radio map with $10^6$ rays and 100 crowns takes 17\,ms, compared with 6.7\,ms without vegetation (Fig.~\ref{fig:r4-cost}b). Thus, \sysname{} incorporates canopy attenuation and directional scattering with only 10.3\,ms of additional runtime, demonstrating that the learned representation enables vegetation-aware ray tracing at large scale.

\subsection{Canopy Morphology Response}
\label{sec:sensitivity}
\label{sec:07_r2}

Can compact canopy descriptors capture directional scattering without reconstructing individual leaves and branches? To examine this question, we use the \physicsmodelshort{} to investigate how canopy morphology and incident RF conditions shape the electromagnetic response, and whether these effects are distinguishable from variations in microscopic foliage arrangements.

\relax\textbf{Similar attenuation, different scattering.}
Across 1,026 state--frequency cells, transmission loss closely follows optical thickness $\tau_v$, consistent with the Beer--Lambert relationship (Fig.~\ref{fig:r2-depth}). However, attenuation alone does not determine scattering direction. Fig.~\ref{fig:r2-pair} shows two crowns with identical transmission loss (1.8\,dB) and scattered-power fraction (0.15), yet their directional patterns differ by 33\,\% total variation (TV). Thus, even knowing the total scattered power is insufficient to determine where that power propagates.

\relax\textbf{Morphology determines scattering behavior.}
We next examine whether directional differences can be explained by measurable canopy properties. We define the backward share as the fraction of scattered power directed into the hemisphere opposite the incident wave's propagation direction. This is particularly relevant to wireless propagation because backward scattering can redirect power toward receivers outside the forward propagation path, an effect that attenuation-only models cannot capture. Across 794 state--frequency cells, this fraction ranges from 18 to 56\,\% and correlates strongly with mean leaf inclination (Spearman $\rho=-0.84$), but not with optical thickness ($\rho=-0.01$; Fig.~\ref{fig:r2-back}). Controlled descriptor sweeps further show that crown size, leaf density, and thickness strongly influence the amount of scattered power, changing $\eta_S$ by 5.2--6.4\,dB across their ranges (Fig.~\ref{fig:descriptors}). Leaf size and orientation also alter its angular distribution, by up to 21 and 13\,\% TV, respectively. These results show that compact morphology descriptors capture how vegetation redistributes power across directions, information that cannot be inferred from optical thickness alone.

\noindent\textbf{Realization noise averages out.}
We examine whether exact leaf and branch placements significantly affect the canopy response. Each reference label averages at least three random realizations of the same canopy state. Across independent realizations, $\eta_S$ labels differ by less than 0.10\,dB in 95\,\% of cases, much smaller than the variation of up to 6.4\,dB induced by changing canopy descriptors (Fig.~\ref{fig:descriptors}). Directional patterns are similarly stable: across 20 realizations, forward and backward scattering shares vary by at most 2.3 percentage points, while a three-realization label differs from the 20-realization mean by 5.8\,\% TV (Fig.~\ref{fig:realizations}). This supports learning ensemble-averaged responses from compact descriptors without reconstructing individual foliage elements.

\relax\textbf{Incident RF conditions also shape the response.}
Even for a fixed canopy, the power distribution depends on incidence angle and polarization. At 2.4\,GHz, changing incidence from overhead to grazing reduces absorption and scattering by approximately 4.9\,dB under V polarization, with less than 0.2\,dB change in transmission. Under H polarization, scattering decreases by only 0.7\,dB (Fig.~\ref{fig:incidence-ablation}). These differences motivate including incident direction and polarization in the portal's RF query.

\begin{figure*}[t]
\centering
\begin{subfigure}[t]{0.184\textwidth}\centering\includegraphics[width=\linewidth]{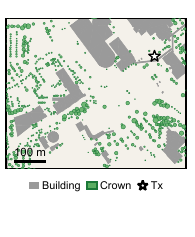}\caption{LiDAR scene}\end{subfigure}\hfill
\begin{subfigure}[t]{0.184\textwidth}\centering\includegraphics[width=\linewidth]{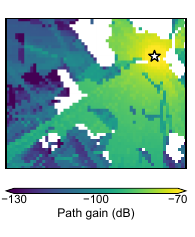}\caption{Path gain}\end{subfigure}\hfill
\begin{subfigure}[t]{0.187\textwidth}\centering\includegraphics[width=\linewidth]{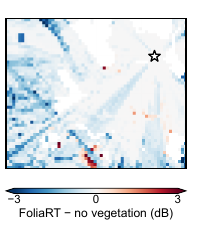}\caption{Change from trees}\end{subfigure}\hfill
\begin{subfigure}[t]{0.226\textwidth}\centering\includegraphics[width=\linewidth]{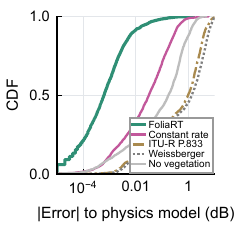}\caption{Error distribution}\end{subfigure}\hfill
\begin{subfigure}[t]{0.212\textwidth}\centering\includegraphics[width=\linewidth]{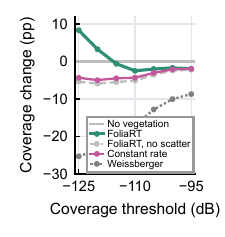}\caption{Coverage change}\end{subfigure}
\caption{\relax\textbf{Coverage on a LiDAR campus scene.}}
\label{fig:downstream-maps}
\Description{LiDAR scene of a campus with buildings and tree crowns, path-gain map with one transmitter, the change caused by trees, cumulative error distributions against the physics model, and coverage change against threshold.}
\end{figure*}

\section{Downstream Applications}
\label{sec:downstream}

\noindent\textbf{Coverage prediction.}
We evaluate \sysname{} in a 3D campus scene augmented with airborne LiDAR, containing 4,305 reconstructed crowns. We first generate reference radio maps using the \physicsmodelshort{} responses applied to Sionna-traced propagation paths, and compare them against \sysname{} and conventional vegetation models. Across eight transmitters and 20,667 receiver--transmitter pairs, \sysname{} achieves 0.015\,dB mean absolute path-gain error, compared with 0.23\,dB for a fitted constant-rate model, 2.63\,dB for ITU-R P.833, and 3.44\,dB for Weissberger (one transmitter shown in Fig.~\ref{fig:downstream-maps}d).

\begin{figure*}[t]
\centering
\includegraphics[width=\textwidth]{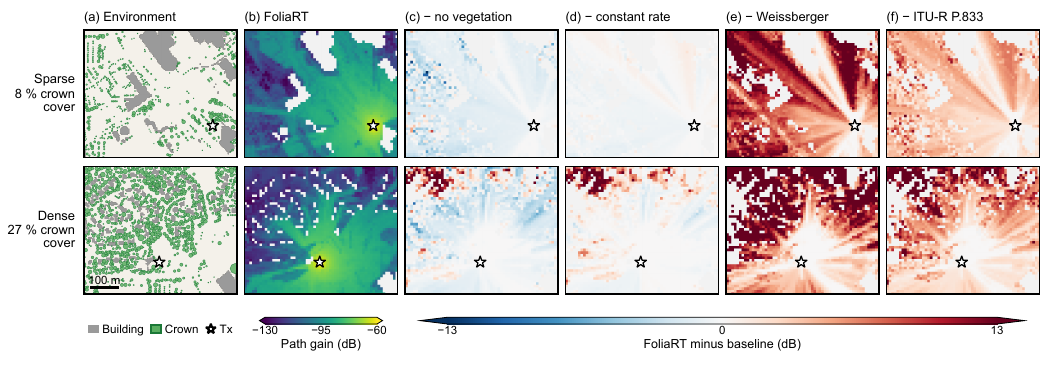}
\caption{\relax\textbf{Coverage maps in sparse and dense tree cover.}}
\label{fig:downstream-coverage-maps}
\Description{Two rows of maps for a sparse and a dense campus window: buildings and tree crowns, path gain predicted by FoliaRT, and its difference from no vegetation and from a constant-rate canopy model.}
\end{figure*}

We next examine how vegetation scattering changes predicted coverage using native \sionnart{} simulations. At a $-125$\,dB path-gain threshold, \sysname{} predicts an average coverage increase of 8.3 percentage points relative to a scene without vegetation, while disabling scattering predicts a 5.4-point decrease across six densely vegetated sites (Fig.~\ref{fig:downstream-maps}e). Scattering can therefore redirect power into otherwise weak-signal regions, changing both the predicted coverage area and its spatial distribution. Fig.~\ref{fig:downstream-coverage-maps} illustrates these differences under sparse (8\,\%) and dense (27\,\%) crown cover. For the dense-window transmitter, scattering increases received power by more than 3\,dB in 11\,\% of the evaluated cells, while its effect is much smaller in sparse vegetation.

\begin{figure}[t]
\centering
\begin{subfigure}[t]{0.49\columnwidth}\centering\includegraphics[width=\linewidth]{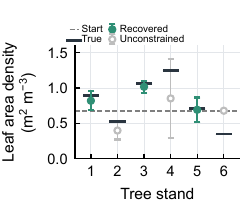}\caption{Leaf density per stand}\end{subfigure}\hfill
\begin{subfigure}[t]{0.49\columnwidth}\centering\includegraphics[width=\linewidth]{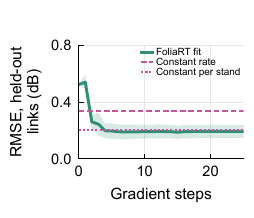}\caption{Error on held-out links}\end{subfigure}
\caption{\relax\textbf{Recovering leaf density from radio observations.}}
\label{fig:downstream-inverse}
\Description{Leaf area density per tree stand, true and recovered, and held-out received-power error against gradient steps.}
\end{figure}

\noindent\textbf{Inverse vegetation sensing.}
We further demonstrate how \sysname{}'s differentiability enables estimating canopy properties from wireless observations. Using synthetic UAV measurements generated with the portal at 5.8\,GHz, we optimize the leaf area density (LAD) of six tree stands and evaluate predictions on held-out flight paths. \sysname{} recovers LAD within 5\,\% mean error for the three sufficiently constrained stands (Fig.~\ref{fig:downstream-inverse}a). Optimization reduces held-out received-power RMSE from 0.52 to 0.19\,dB, compared with 0.34\,dB for a fitted constant-rate model and 0.21\,dB for a separately fitted loss rate per stand (Fig.~\ref{fig:downstream-inverse}b). Stands with limited observations are less accurately recovered, highlighting the importance of measurement coverage for inverse vegetation sensing.

\ifincludeoutline
\section{Discussion and Limitations}
\label{sec:09}

\relax\textbf{Simulation-to-reality gap and broader applications.}
While our field evaluation demonstrates improved received-power prediction, broader validation across environments, seasonal vegetation changes, and downstream networking tasks remains challenging. A key limitation is the scarcity of datasets combining wireless measurements with detailed canopy characterization and independently calibrated propagation environments. Future work could leverage the differentiability of the learned portal to jointly refine uncertain canopy properties and other scene parameters using real wireless measurements. This would enable studies of seasonal canopy changes and their impact on wireless coverage, as well as more direct evaluation of network planning decisions.

\relax\textbf{Canopy characterization.}
Like conventional ray tracing, \sysname{} takes scene properties as inputs, although Sec.~\ref{sec:downstream} shows that they can also be inferred from radio observations. LiDAR and remote sensing can estimate canopy geometry and morphology, but tree-specific dielectric properties and internal leaf and twig arrangements remain uncertain. \sysname{} therefore models the average response across microscopic realizations rather than the exact structure of an individual tree. Adding more dense, large crowns to the training corpus would further broaden its coverage.

\relax\textbf{Modeling scope.} The \physicsmodelshort{} relies on far-field inter-element coupling, a thin-cylinder model for woody elements, and approximations for forward transmission, ray chords, and canopy interfaces. Extending \sysname{} to millimeter-wave frequencies would require revisiting these assumptions. The current model also assumes static vegetation with fixed moisture and predicts directional power rather than coherent phase, delay, or CSI.  Modeling time-varying vegetation and coherent channel responses remains future work.

\section{Conclusion}
\label{sec:10}

We presented \sysname{}, a reusable neural canopy model that captures transmission, absorption, and directional scattering without explicitly reconstructing individual foliage elements. By learning from an electromagnetic scattering model and integrating with \sionnart{}, \sysname{} enables efficient vegetation-aware ray tracing. Our evaluation demonstrates improved received-power prediction on real-world measurements, while downstream applications illustrate its utility for coverage prediction and inverse vegetation sensing.

\fi
\bibliographystyle{ACM-Reference-Format}
\bibliography{references}
\appendix
\begin{figure*}[!t]
  \centering
  \includegraphics[width=0.85\textwidth]{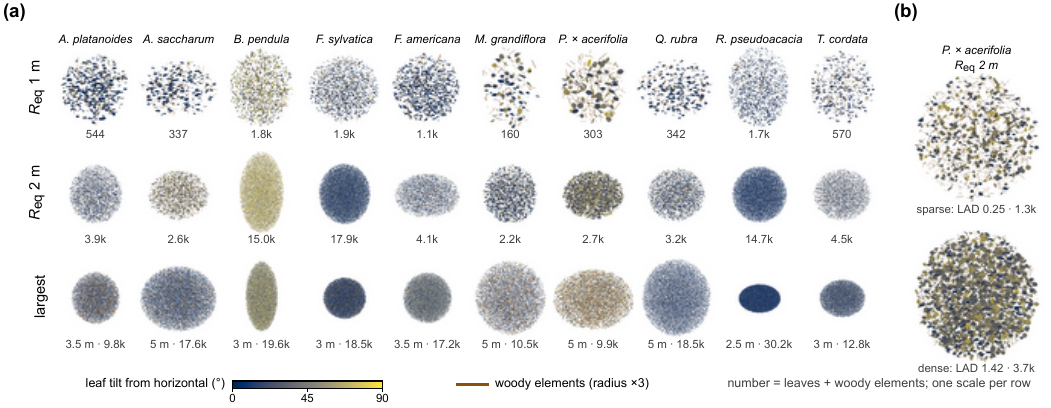}
  \caption{\relax\textbf{Synthetic crowns.} (a) One \realization{} per species at three sizes. (b) A sparse and a dense crown of the same size. Color: leaf tilt.}
  \label{fig:a-gallery}
  \Description{Rendered synthetic crowns of ten species at three sizes, and a sparse and a dense crown, with leaves colored by tilt.}
\end{figure*}

\section{Physics Model}
\label{app:a}

\subsection{Crown generation and element models}
\label{app:geometry}
\label{app:elements}
\label{app:f-frames}

Each \canopystate{} defines a spheroidal envelope with horizontal and vertical radii $R_h$ and $R_v$. Leaves are placed as thin dielectric discs until their total one-sided area reaches $\mathrm{LAD}\,V_{\mathrm{env}}$, with $V_{\mathrm{env}}=4\pi R_h^2R_v/3$. Leaf radii are sampled around the state mean and inclinations from a Beta law~\cite{goel1984beta}. Fine woody elements are finite cylinders generated to meet the prescribed woody volume fraction. Elements are placed at random under non-overlap constraints, and each \realization{} uses an independent seed. A 1\,m crown holds 160--1,900 elements, and the largest crowns up to 30,200 (Fig.~\ref{fig:a-gallery}).

Leaves follow the resistive-sheet solution for thin dielectric discs~\cite{koh2005thindisks}, and woody elements use the internal field of an infinite cylinder~\cite{karam1988vegetation}. Permittivity follows a moisture-dependent vegetation model~\cite{ulaby1987dielectricII} at a leaf moisture of 0.6 wet-mass fraction. Against the full-wave solver ADDA~\cite{yurkin2011adda}, the leaf model holds up to $kr_\ell=2.52$ at 1.9--3.5\,GHz and $kr_\ell=4.56$ at 5.8\,GHz, and the cylinder error falls with electrical length, from 2.0\,dB at $kL<2$ to 0.39\,dB at $kL>10$. ADDA itself has a discretization uncertainty of 0.3--0.4\,dB for the woody element of the small validation crown.

Responses are stored in an incidence-aligned frame whose pole is the incident direction of travel and whose zero azimuth is the plane of incidence, which contains the V polarization. Because the envelope is a spheroid and leaf azimuths are uniform, the response is invariant under rotation about the vertical. Labels are therefore computed at zero azimuth, and the ray tracer rotates $P_b$ by the ray's azimuth and resolves its polarization into V and H.

\subsection{Coupled-field calculation}
\label{app:coupling_math}

Let element $i$ at $\mathbf r_i$ have scattering amplitude $\mathbf f_i(\hat{\mathbf k}_s,\hat{\mathbf k}_i)$, and let $r_{ij}=\|\mathbf r_j-\mathbf r_i\|$ and $\hat{\mathbf r}_{ij}=(\mathbf r_j-\mathbf r_i)/r_{ij}$. With the $e^{-i\omega t}$ convention, the field sent from $i$ toward $j$ at scattering order $n+1$ is
\begin{equation}
\mathbf b_{j\leftarrow i}^{(n+1)}=\frac{e^{ikr_{ij}}}{r_{ij}}\sum_c\mathbf f_i(\hat{\mathbf r}_{ij},\hat{\mathbf k}_{ic})\,\mathbf b_{ic}^{(n)},\quad i\neq j,
\label{eq:coupling_recursion}
\end{equation}
where $c$ runs over the incident wave and all other elements. The first order is the incident plane wave. The crown's far field is the coherent sum $\mathbf F=\sum_n\mathbf F^{(n)}$ with
\begin{equation}
\mathbf F^{(n)}(\hat{\mathbf k}_s)=\sum_j e^{-ik\hat{\mathbf k}_s\cdot\mathbf r_j}\sum_c\mathbf f_j(\hat{\mathbf k}_s,\hat{\mathbf k}_{jc})\,\mathbf b_{jc}^{(n)},
\label{eq:order_farfield}
\end{equation}
and absorption follows from the total field exciting each element. Eqs.~\eqref{eq:coupling_recursion} and~\eqref{eq:order_farfield} form the far-field Foldy--Lax system~\cite{foldy1945multiple,lax1951multiple}. To reduce the cost, each element response is expanded in separable angular modes (Zernike modes for leaves, with Legendre factors for cylinders), and incoming contributions are summed into these modal states before they are propagated. The work then grows roughly quadratically with the number of elements. The reduction is exact and reproduces the direct element-by-element sum to $10^{-11}$. We iterate until the relative change of scattered and absorbed power falls below $10^{-3}$ at 1.9 and 2.4\,GHz and $3\times10^{-4}$ at 3.5 and 5.8\,GHz. Most crowns converge in 3--4 orders at 2.4\,GHz and within 8 at the higher bands.

\subsection{Reducing computation}
\label{app:reduction}

The direct coupling formulation retains the fields arriving from different directions at each element. Evaluating the outgoing field toward every other element requires repeatedly summing these incoming contributions. We avoid this redundancy by representing the element's induced currents in a spatial basis, analogous to representing a signal using Fourier coefficients.

\paragraph{Modal representation.}
For leaves, we use Zernike polynomials, an orthogonal basis over a circular disc~\cite{zernike1934,janssen2002enz}. Each basis function $Z_n^m(\rho,\varphi)$ describes a spatial variation across the disc, where $\rho$ and $\varphi$ are normalized radial and angular coordinates. For woody elements, we combine Zernike polynomials over the circular cross-section with Legendre polynomials $P_\ell(2z/L)$ along the cylinder axis~\cite{abramowitz1964}, where $L$ is its length and $z$ is measured from its center. These bases allow us to represent the induced currents using a finite set of coefficients rather than evaluating the response independently for every pair of incident and outgoing directions.

\paragraph{Reduced coupling.}
Using the separable representation in Eq.~\eqref{eq:modal}, we first accumulate the incoming fields into modal amplitudes:
\begin{equation}
a_{im}^{(n)}
=
\sum_c
\mathbf v_{im}(\hat{\mathbf k}_{ic})^\top
\mathbf b_{ic}^{(n)}.
\label{eq:modal_accum}
\end{equation}
Here, $c$ indexes the field components arriving at element $i$ at scattering order $n$. Once these amplitudes are computed, the field propagated from element $i$ to element $j$ becomes
\begin{equation}
\mathbf b_{j\leftarrow i}^{(n+1)}
\approx
\frac{e^{ikr_{ij}}}{r_{ij}}
\sum_{m=1}^{K_i}
\mathbf u_{im}(\hat{\mathbf r}_{ij})a_{im}^{(n)},
\label{eq:modal_propagation}
\end{equation}
where $K_i$ is the number of retained modes for element $i$. Thus, all incoming fields are combined once before evaluating the outgoing fields. For a fixed modal resolution $K$, this reduces the per-order computation from $O(N_e^3)$ to $O(N_e^2K)$.

\paragraph{Numerical accuracy and implementation.}
We select the expansion orders according to the electrical dimensions and material properties of each element. The implementation uses truncation-error bounds of $10^{-8}$ for the leaf expansion and $10^{-14}$ for the woody-element expansion, together with direct comparisons against the unreduced scattering formulations. These bounds characterize the numerical factorization, not the physical accuracy of the underlying element models. The convergence of the multiple-scattering series is distinct from the truncation of the modal expansions. The GPU implementation evaluates pairwise interactions in tiles to limit memory usage.

\subsection{When far-field coupling holds}
\label{app:teacher-validation}
\label{app:coupling_regime}

Eq.~\eqref{eq:coupling_recursion} lets each element see its neighbors as point sources in their far zone. This picture holds once two elements sit farther apart than the Fraunhofer distance $d_F=2D^2/\lambda$ of a leaf of diameter $D$. For a leaf of 3.75\,cm radius, $d_F$ is 9.0\,cm at 2.4\,GHz and 21.8\,cm at 5.8\,GHz. We test the approximation against two solvers that keep every near-field term (Table~\ref{tab:pairs}). The T-matrix code TERMS~\cite{schebarchov2022terms} agrees within 0.23\,\% on 25 leaf-like spheroids spaced about one wavelength apart, and within 0.85\,\% when their gaps shrink to 6\,mm. For leaf pairs, ADDA~\cite{yurkin2011adda} shows that the errors at 2.4 and 5.8\,GHz fall on one curve when spacing is measured in units of $d_F$, and drop below 5\,\% once leaf centers are more than about $0.9\,d_F$ apart.

The median nearest-leaf spacing in our dataset is 1.30, 1.01, 0.68, and 0.41\,$d_F$ at 1.9, 2.4, 3.5, and 5.8\,GHz. Coupling is therefore accurate at the two lower bands, where random clusters of 5--30 leaves err by a median below 2\,\% and 0.5\,m crowns of up to 236 leaves match ADDA's power split within 0.42 percentage points. At 5.8\,GHz leaves are usually closer than $d_F$, and pairs at typical spacing err by up to 16\,\%. The crown-level comparison of Sec.~\ref{sec:07_r1} includes this error.

\begin{table}[H]
\centering
\caption{Far-field coupling against near-field solvers. Error in cross section, or in the power split (pp).}
\label{tab:pairs}
\footnotesize
\setlength{\tabcolsep}{3pt}\renewcommand{\arraystretch}{1.08}
\begin{tabular}{@{}llll@{}}
\toprule
\relax\textbf{Reference} & \relax\textbf{Scatterers} & \relax\textbf{Spacing} & \relax\textbf{Error}\\
\midrule
TERMS, 2.4\,GHz & 25 spheroids & gap 12\,cm & 0.23\,\%\\
TERMS, 2.4\,GHz & 50 spheroids & gap 6\,mm & 0.85\,\%\\
ADDA, 2.4\,GHz & Leaf pairs & $\geq1.3\,d_F$ & 2.4\,\%\\
ADDA, 2.4\,GHz & Leaf pairs & $\geq0.2\,d_F$ & 12\,\%\\
ADDA, 5.8\,GHz & Leaf pairs & $\geq0.55\,d_F$ & 16\,\%\\
ADDA, 2.4\,GHz & 5--30 leaves & random & $<2$\,\% (median)\\
ADDA, 2.4\,GHz & 0.5\,m crowns & LAD 0.5--2 & 0.42\,pp\\
\bottomrule
\end{tabular}
\end{table}

\subsection{A measured tree}
\label{app:dejong}

\begin{figure}[!t]
  \centering
  \includegraphics[width=\columnwidth]{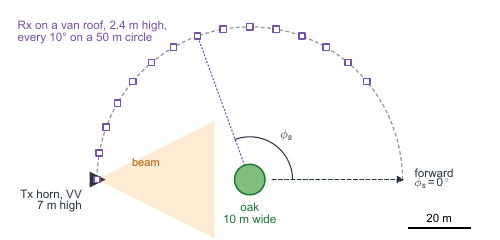}\\[2pt]
  \includegraphics[width=\columnwidth]{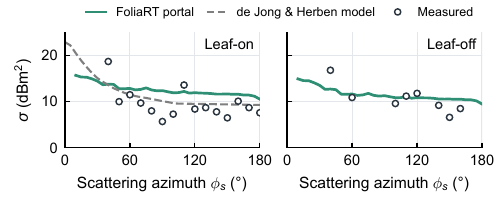}
  \caption{\relax\textbf{A full-size oak, with and without leaves.} Top: the measurement of~\cite{dejong2004tree}, to scale. Bottom: measured VV cross section and the portal's prediction at 1.9\,GHz.}
  \label{fig:dejong}
  \Description{Top: plan view of the measurement, a transmitting horn 50 m from an oak and receiver positions every 10 degrees on a 50 m circle. Bottom: bistatic cross section against scattering azimuth, measured and predicted, for leaf-on and leaf-off conditions.}
\end{figure}

The full-wave checks stop at crowns about one meter across. To check a full-size tree, we compare against de Jong and Herben~\cite{dejong2004tree}, who illuminated an isolated oak, 10\,m wide and 8\,m tall, at 1.9\,GHz with a horn 50\,m away and measured its VV bistatic cross section from points on a 50\,m circle around the crown, with and without leaves (Fig.~\ref{fig:dejong}, top). A wideband channel sounder separates the tree's echo from the direct wave by its delay. We take the \canopystate{} from their inventory: 420 leaves per m$^3$ of 3.7\,cm radius (LAD 1.8\,m$^2$\,m$^{-3}$) with random orientation, and their two finest branch classes (radius up to 7\,mm) as fine wood. The three larger classes belong to the scene geometry in \sysname{} and are left out. The leafless state drops the leaves. This crown is larger than every training crown and denser than the trees of Table~\ref{tab:canopy-state-main}, and the portal is not trained at 1.9\,GHz, so this tests extrapolation. Because the portal predicts power summed over polarizations, we scale it by the VV share of the \physicsmodelshort{} labels at this band and incidence (0.8).

Without any fitting, the portal lies 3.0\,dB above the measured median with leaves and 1.3\,dB above without (Fig.~\ref{fig:dejong}). Once this offset is removed, the angular shape matches within 1.3 and 1.1\,dB, as close as de Jong and Herben's own model of this tree (1.4\,dB). The portal also reproduces the seasonal result of the measurement: the leafless tree scatters almost as strongly as the leafy one. A 0.2\,mm leaf is thin compared with a 16\,cm wavelength, so at 1.9\,GHz the wood carries much of the response, as their attenuation budget also shows. The largest miss, 4--5\,dB, is at $40^\circ$, the most forward measured angle.

\section{Canopy-Response Dataset}
\label{app:b}

\subsection{Labels}
\label{app:response-contract}

For a \realization{} $g$ and incident wave $\mathbf q$, let $\eta_A(g,\mathbf q)$ be the absorbed fraction of the incident power on the projected crown area, and $s_b(g,\mathbf q)$ the fraction scattered into angular bin $b$, summed over outgoing polarizations. Bins inside a forward cone $\mathcal C_\delta$ count as transmitted:
\begin{equation}
\eta_S(g,\mathbf q)=\sum_{b\notin\mathcal C_\delta}s_b(g,\mathbf q),\qquad
\eta_T(g,\mathbf q)=1-\eta_A(g,\mathbf q)-\eta_S(g,\mathbf q).
\end{equation}
A label averages power over \realizations{} before the pattern is normalized,
\begin{equation}
\overline\eta_S=\mathbb E_g[\eta_S(g,\mathbf q)],\qquad
P_b=\frac{\mathbb E_g[s_b(g,\mathbf q)]}{\overline\eta_S},\quad b\notin\mathcal C_\delta,
\label{eq:ensemble-normalization}
\end{equation}
so a \realization{} that scatters more power counts proportionately more. Patterns use an incidence-aligned HEALPix grid~\cite{gorski2005healpix} with $N_{\mathrm{side}}=32$ (12,288 bins). The half-angle $\delta$ is the narrowest stable grid angle that contains the forward diffraction lobe of a 1\,m crown: $7.94^\circ$ at 1.9--3.5\,GHz and $5.92^\circ$ at 5.8\,GHz.

\begin{figure}[H]
  \centering
  \includegraphics[width=\columnwidth]{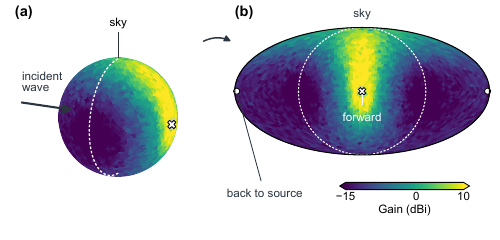}
  \caption{\relax\textbf{From the sphere to the map.} One label on (a) the sphere of outgoing directions and (b) the Mollweide map. Dashed: edge of the forward hemisphere.}
  \label{fig:projection}
  \Description{A scattering pattern painted on a sphere next to the same pattern on a Mollweide map, with the forward direction, the source direction and the sky side marked.}
\end{figure}

\begin{figure}[H]
  \centering
  \includegraphics[width=\columnwidth]{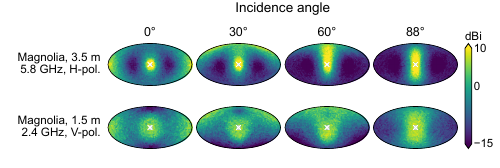}
  \caption{\relax\textbf{Scattering patterns change with incidence.}}
  \label{fig:a-incidence}
  \Description{Mollweide maps of the scattering gain of two crowns at incidence 0, 30, 60 and 88 degrees.}
\end{figure}

Patterns are drawn as Mollweide maps of the sphere of outgoing directions (Fig.~\ref{fig:projection}). The map center is the incident wave's direction of travel, its left and right edges point back toward the source, and its top is the sky side of the plane of incidence. The power split changes with incidence (Fig.~\ref{fig:incidence-ablation}), and so does the pattern: the forward lobe spreads along the plane of incidence as the wave tilts toward grazing (Fig.~\ref{fig:a-incidence}).

\subsection{Coverage and partitions}
\label{app:corpus}

We split training, validation, and test data by \canopystate{}, so no query of a test state is seen in training (Table~\ref{tab:corpus-detail}). The test sets hold 95 unseen states, 92 states of a held-out species (\emph{Acer platanoides}), and 16 crowns of 4--5\,m. The 1.9 and 3.5\,GHz test cells reuse the geometry of states from every partition and therefore test a new frequency on known geometry. At large sizes, memory limits favor low leaf density and little fine wood (median LAD 0.26 against 0.51\,m$^2$\,m$^{-3}$ in training).

\begin{table}[H]
\centering
\caption{Coverage of the canopy-response dataset.}
\label{tab:corpus-detail}
\footnotesize
\setlength{\tabcolsep}{3.0pt}\renewcommand{\arraystretch}{1.1}
\begin{tabular}{@{}p{0.40\columnwidth}p{0.52\columnwidth}@{}}
\toprule
\textbf{Dimension} & \textbf{Coverage}\\
\midrule
Frequency & 1.9, 2.4, 3.5, 5.8~GHz\\
Incidence & 0--88$^\circ$, V/H polarization\\
Canopy size & $R_{\mathrm{eq}}$ 0.5--3.5~m, plus 4--5~m test crowns\\
State--frequency cells & 1,064\\
Realizations & 3,460\\
Query records & 77,994\\
\bottomrule
\end{tabular}
\end{table}

\section{Learned Portal and Baselines}
\label{app:d}
\label{app:d-training}

The power network reads 19 raw inputs (the nine descriptors of Table~\ref{tab:canopy-state-main} and the incident wave) together with 17 physics descriptors and 4 element features, all computed without a coupled solve. Its softmax output gives the transmitted, absorbed, and scattered fractions, and its ensemble averages the member softmaxes. At 1.9\,GHz, below the frequency range of the element features, a single 36-input network without them is used. The pattern network reads the 19 raw inputs and predicts spherical-harmonic coefficients that correct a single-scattering and coherent-lobe template, and the result is normalized outside the forward cone. The baselines use the same partitions: DeepONet~\cite{lu2021deeponet} with a $4\times512$ branch, a $2\times256$ trunk, and 128 basis functions (seven power and three pattern members), an MLP of width 128 on the raw inputs (three members), and ridge regression on the raw inputs. Table~\ref{tab:hyperparameters} lists the training settings.

\begin{table}[H]
\centering
\caption{Training settings of the \learnedportal{}.}
\label{tab:hyperparameters}
\footnotesize
\setlength{\tabcolsep}{4pt}\renewcommand{\arraystretch}{1.08}
\begin{tabular}{@{}p{0.25\columnwidth}p{0.70\columnwidth}@{}}
\toprule
\textbf{Setting} & \textbf{Value}\\
\midrule
Training data & 436 training and 97 validation states; 2.4 and 5.8\,GHz\\
Power network & $2\times256$ MLP, dropout 0.1; 19 raw + 17 physics + 4 element inputs\\
Pattern network & $4\times128$ MLP, dropout 0.2; spherical harmonics to degree 12 on the template\\
Power loss & Aitchison distance between predicted and label fractions plus twice the squared log error of $\eta_S$, weighted by label noise\\
Optimizer & Power: lr $2\times10^{-3}$, wd $10^{-3}$; pattern: lr $10^{-3}$, wd $10^{-2}$\\
Schedule & 5\,\% warm-up, gradient clip 1.0; power: batch 16, 200 epochs; pattern: batch 64, 150 epochs\\
Ensembles & Power: 7 members, mean of softmaxes; pattern: 3 members\\
Model selection & Validation states only\\
\bottomrule
\end{tabular}
\end{table}

\section{Field-Study Setup}
\label{app:field}

Table~\ref{tab:field} lists the settings of the field study in Sec.~\ref{sec:07_headline}. All models share the scene, the rays, the calibration, and the knife-edge correction, and differ only in how they treat the trees. Three route segments at the stand boundary are excluded because the leaf-off LiDAR misses part of the summer crown extent there.

\begin{table}[H]
\centering
\caption{Settings of the field study.}
\label{tab:field}
\footnotesize
\setlength{\tabcolsep}{3pt}
\renewcommand{\arraystretch}{1.1}
\begin{tabular}{@{}>{\raggedright\arraybackslash}p{0.27\columnwidth}>{\raggedright\arraybackslash}p{0.69\columnwidth}@{}}
\toprule
\textbf{Item} & \textbf{Setting}\\
\midrule
Measurements & AERPAW UAV dataset~\cite{dickerson2025aerpawdata}, 15 July 2024\\
Link & UAV at 40\,m with a vertical dipole, receiver 11\,m above ground, 320\,m to 1.1\,km, 3.32\,GHz\\
Received power & Matched filter on the periodic sounding signal, two flights and two channels, averaged over 25\,m route segments\\
Scored values & 115 segments, 50 with a crown on the direct ray, 3 boundary segments excluded: 47 segments, 186 values\\
Crowns & Position and horizontal radius from airborne LiDAR, vertical semi-axis 0.347 times tree height; 33,042 crowns, 319 \canopystates{}\\
Leaf area density & 0.34\,m$^2$\,m$^{-3}$, from a leaf area index of 3.5\\
Leaf traits & Leaf radius 3.55\,cm, thickness 137\,$\mu$m, Beta law (2.55, 3.04)\\
Woody content & 0.12\,L\,m$^{-3}$, from TreeMap and allometry~\cite{jenkins2003biomass}\\
Ray tracing & \sionnart{} 2.2.0, scene without trees, $2\times10^6$ rays, depth 2\\
Calibration & One constant per flight and channel: median of measured minus tree-free power on 27 open segments\\
Knife edge & ITU-R P.526~\cite{ituP526}, added in power\\
ITU RET & ITU-R P.833 radiative energy transfer per crown~\cite{ituP833}\\
ITU empirical & ITU-R P.833-10 Eq.~(4), per stretch of canopy\\
Weissberger & Total crown depth on the direct ray~\cite{weissberger1982trees}\\
\bottomrule
\end{tabular}
\end{table}

\section{Artifacts and Use of AI Tools}
\label{app:g-artifacts}

Use of Generative AI. We used Claude Code as an AI-assisted programming tool to develop and refactor portions of the data-generation, model-training, evaluation, and figure-generation code. The authors designed the experiments, supervised the implementation, and reviewed the resulting code, analyses, and reported findings.

\end{document}